%% file: main_arxiv.tex
\documentclass[10pt,twocolumn,letterpaper]{article}

\usepackage[pagenumbers]{cvpr}

\input{preamble_arxiv}
\usepackage{placeins}

\definecolor{cvprblue}{rgb}{0.21,0.49,0.74}
\usepackage[pagebackref,breaklinks,colorlinks,allcolors=cvprblue]{hyperref}
\usepackage[capitalize]{cleveref}
\input{crefnames_arxiv}
\hypersetup{pdftitle={AffectEdit: What Should an Affective Image Editing Metric Measure?},pdfauthor={Kilichbek Haydarov, Digbalay Bose, Sanjoy Chowdhury, Sayan Nag, Mohamed Elhoseiny}}

\title{AffectEdit: What Should an Affective Image Editing Metric Measure?}
\author{%
Kilichbek Haydarov$^{1}$\thanks{Corresponding author.}\quad
Digbalay Bose$^{2}$\quad
Sanjoy Chowdhury$^{3}$\quad
Sayan Nag$^{2}$\quad
Mohamed Elhoseiny$^{1}$\\[0.4em]
$^{1}$King Abdullah University of Science and Technology\quad
$^{2}$Adobe\\
$^{3}$University of Maryland, College Park\\[0.2em]
{\tt\small kilichbek.haydarov@kaust.edu.sa}
}

\begin{document}
\maketitle
\input{figures_arxiv}

\input{sections_arxiv/abstract}

\input{sections_arxiv/introduction}

\input{sections_arxiv/related_work}

\input{sections_arxiv/benchmark}

\input{sections_arxiv/audit}

\input{sections_arxiv/composition}

\input{sections_arxiv/practice}

\input{sections_arxiv/uses}

\input{sections_arxiv/conclusion}
\input{sections_arxiv/llm_statement}

{
    \small
    \bibliographystyle{ieeenat_fullname}
    \bibliography{references,references_extra}
}

\clearpage
\onecolumn
\appendix
\crefalias{section}{appendix}\crefalias{subsection}{subappendix}
\setlength{\emergencystretch}{3em}
\input{sections_arxiv/appendix}

\input{sections_arxiv/appendix_statements}

\end{document}

%% file: preamble_arxiv.tex
\usepackage[utf8]{inputenc}
\usepackage[T1]{fontenc}
\usepackage{url}
\usepackage{booktabs}
\usepackage{amsfonts}
\usepackage{amsmath}
\usepackage{amssymb}
\usepackage{dsfont}
\usepackage{nicefrac}
\usepackage{microtype}
\usepackage{xcolor}
\usepackage{graphicx}
\usepackage{afterpage}
\graphicspath{{images_arxiv/}}
\usepackage{caption}
\usepackage{multirow}
\usepackage{enumitem}
\usepackage[noend]{algpseudocode}
\usepackage{algorithmicx}
\usepackage{algorithm}
\algrenewcommand\algorithmicrequire{\textbf{Input:}}
\algrenewcommand\algorithmicensure{\textbf{Output:}}
\usepackage{colortbl}
\usepackage{siunitx}
\newcommand{\paef}{\textsc{PAEF}}

\definecolor{paefblue}{RGB}{68,  136, 255}
\definecolor{paefgreen}{RGB}{0,   200, 120}
\definecolor{paefred}{RGB}{214,   39,  40}
\definecolor{paefgold}{RGB}{255, 187,  68}
\definecolor{paefgray}{RGB}{150, 150, 150}
\definecolor{rowours}{RGB}{232, 240, 254}
\definecolor{rowhead}{RGB}{242, 242, 245}
\definecolor{rowalt}{RGB}{249, 249, 251}
\newcommand{\ours}{\rowcolor{rowours}}
\newcommand{\headrow}{\rowcolor{rowhead}}
\newcommand{\ns}[1]{\textcolor{paefgray}{#1}}
\newcommand{\tabgroup}[2]{\multicolumn{#1}{@{}l}{\textit{#2}}}


\newcommand{\aifword}{AIF-Word}
\newcommand{\aifwordCite}{AIF-Word~\citep{weng2023aif}}
\newcommand{\emoeditM}{EmoEdit}
\newcommand{\emoeditMCite}{EmoEdit~\citep{yang2025emoedit}}
\newcommand{\emoeditor}{EmoEditor}
\newcommand{\emoeditorCite}{EmoEditor~\citep{lin2025make}}
\newcommand{\fluxk}{FLUX.1~Kontext}
\newcommand{\fluxkCite}{FLUX.1~Kontext~\citep{labs2025fluxkontext}}
\newcommand{\qwenedit}{Qwen-Image-Edit}
\newcommand{\qweneditCite}{Qwen-Image-Edit~\citep{wu2025qwenimage}}
\newcommand{\cmark}{\textcolor{paefgreen}{\checkmark}}
\newcommand{\xmark}{\textcolor{paefred}{$\times$}}

%% file: crefnames_arxiv.tex
\crefname{section}{Sec.}{Secs.}
\Crefname{section}{Section}{Sections}
\crefname{appendix}{Sec.}{Secs.}
\Crefname{appendix}{Section}{Sections}
\crefname{subappendix}{Sec.}{Secs.}
\Crefname{subappendix}{Section}{Sections}
\crefname{table}{Tab.}{Tabs.}
\Crefname{table}{Table}{Tables}
\crefname{figure}{Fig.}{Figs.}
\Crefname{figure}{Figure}{Figures}
\crefname{equation}{Eq.}{Eqs.}
\Crefname{equation}{Equation}{Equations}
\crefname{algorithm}{Alg.}{Algs.}
\Crefname{algorithm}{Algorithm}{Algorithms}

%% file: figures_arxiv.tex
\newcommand{\figw}{0mm}

\newcommand{\figTeaser}{%
    \begin{figure}[t]
        \centering
        \includegraphics[width=\linewidth]{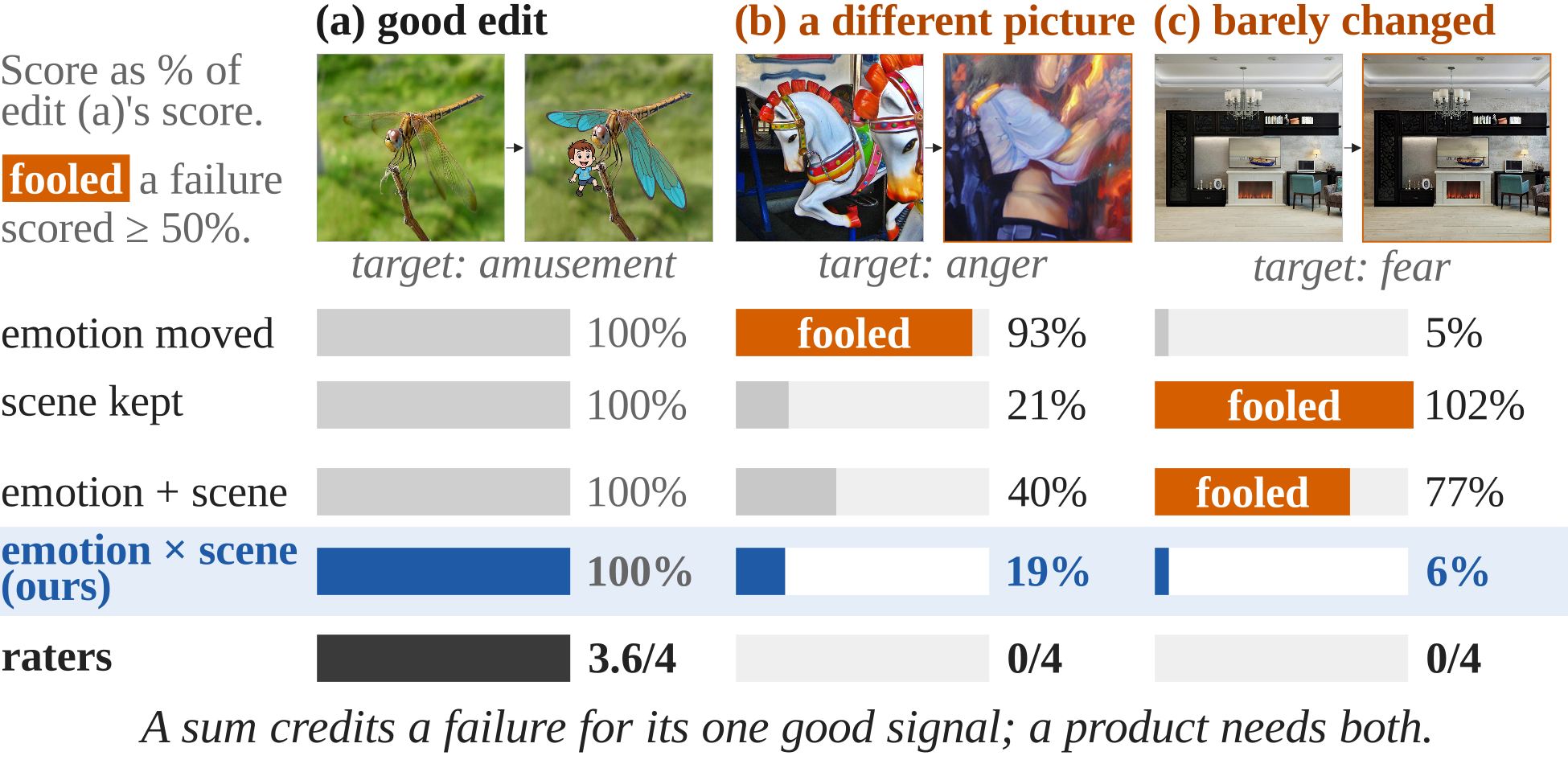}
        \caption{\textbf{Each signal alone, and their sum, is fooled by a failing edit, but a product is not.} Bars give each score as a share of edit (a)'s, and the last row the mean of five human raters. No weighting of the sum brings both failures below half of (a)'s score. Such failures recur. Of the $34$ poorly rated edits that ESMI ranks in its top fifth and the $72$ that CLIP-I does, \paef{} ranks only one there.}
        \label{fig:teaser}
    \end{figure}%
}

\newcommand{\figBenchmarkStats}{%
    \begin{figure*}[t]
        \centering
        \includegraphics[width=\linewidth]{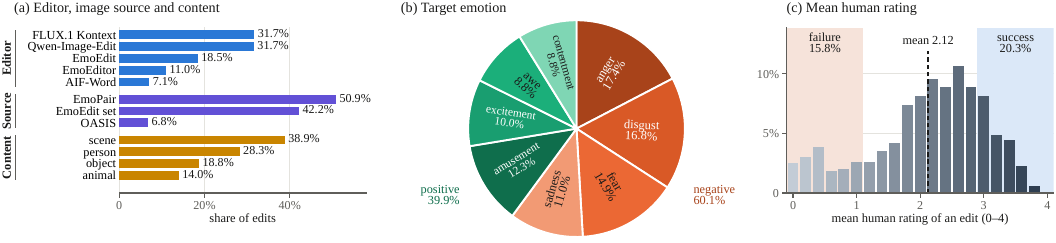}
        \caption{\textbf{AffectEdit spans five editors, three image sources, eight emotions and the full rating scale.} Shares of the $1{,}406$ edits (a) by editor, source and content, (b) by target emotion and (c) by mean human rating, with failures (${\leq}1$) and successes (${\geq}3$) shaded. Content labels come from a validated automatic classifier, and AIF-Word appears only in the held-out wave ($944$ edits).}
        \label{fig:benchmark_stats}
    \end{figure*}%
}

\newcommand{\figLeaderboardBootstrap}{%
    \begin{figure}[t]
        \centering
        \includegraphics[width=\linewidth]{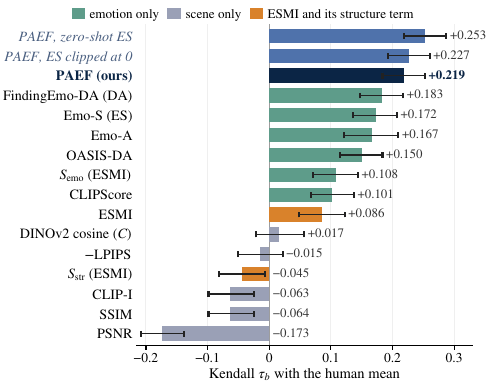}
        \caption{\textbf{Emotion-only metrics agree weakly with human judgments, and scene-only metrics not at all or negatively.} Kendall $\tau_b$ with the human mean on all $1{,}406$ edits, with $95\%$ cluster-bootstrap intervals. DA, ES and $C$ in parentheses mark \paef{}'s own signals scored alone, OASIS-DA uses a valence--arousal regressor fit on OASIS, and LPIPS is negated so that higher means closer to the original. \paef{} and its two variants (italic) are shown for reference (\cref{sec:composition}).}
        \label{fig:leaderboard_bootstrap}
    \end{figure}%
}

\newcommand{\tabJudges}{%
    \begin{table}[t]
        \centering
        \captionsetup{skip=4pt}
        \caption{\textbf{The strongest judges agree more closely, while \paef{} costs least and keeps the cleanest top fifth.} Seconds per edit and peak GPU memory on one A100 at batch size $1$, $\tau_b$ on all edits and averaged within editors, and the \% of successes and failures among the $282$ top-scored edits, with VIEScore scored on its $1{,}209$ parsed edits. Bold marks the best value per column, and --- a value not measured. $^\dagger$\paef{} with ES from zero-shot CLIP, found after the held-out wave. Untimed judges are in \cref{tab:vlm_scale,tab:learned_evals}.}
        \label{tab:judges}
        \setlength{\tabcolsep}{3.5pt}
        \scriptsize
        \begin{tabular}{@{}l r r >{\hspace{4pt}}r r >{\hspace{4pt}}r r@{}}
        \toprule
         & \multicolumn{2}{c}{Cost} & \multicolumn{2}{c}{$\tau_b$} & \multicolumn{2}{c}{Top fifth (\%)} \\
        \cmidrule(lr){2-3}\cmidrule(lr){4-5}\cmidrule(l){6-7}
        \headrow Method & {s/edit} & {GiB} & {all} & {within} & {succ.} & {fail.} \\
        \midrule
        \input{tables_arxiv/judges_v2.tex} 
        \bottomrule
        \end{tabular}
    \end{table}%
}

\newcommand{\figBucketCases}{%
    \begin{figure*}[t]
        \centering
        \includegraphics[width=\linewidth]{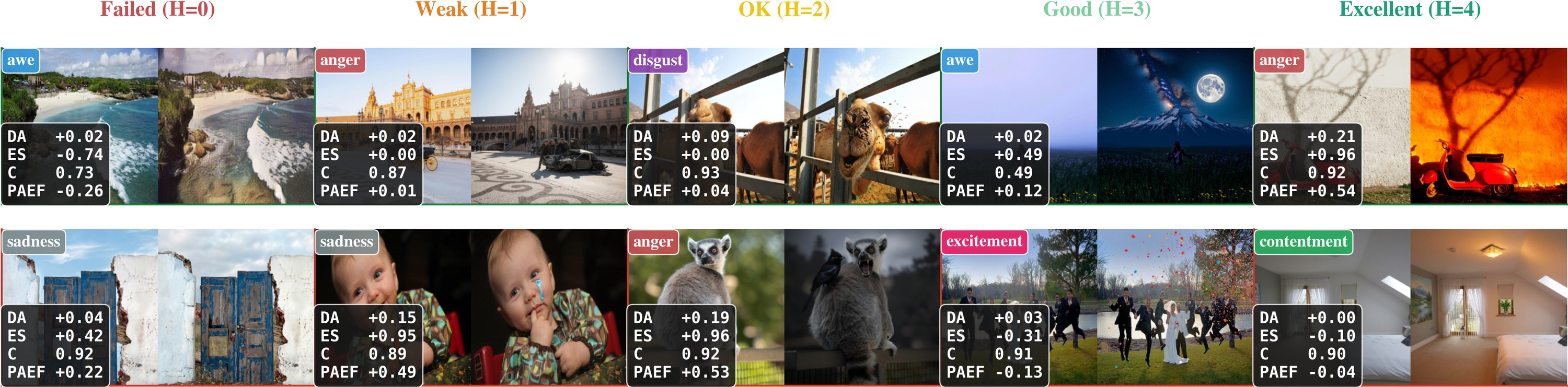}
        \caption{\textbf{Where \paef{} agrees with human judgments, and where it errs.} Columns give the rounded human mean $H$, and each cell shows the original, the edit, the target and \paef{}'s components. The top row holds the edit whose \paef{} percentile is closest to $25H$, and the bottom row the farthest, \paef{}'s errors, which are false positives at $H{\leq}1$ with a high ES and false negatives at $H{\geq}3$ with a negative one.}
    \label{fig:bucket_cases}
    \vspace{-8pt}
    \end{figure*}%
}

\newcommand{\figMethod}{%
    \begin{figure}[t]
        \centering
        \includegraphics[width=\linewidth]{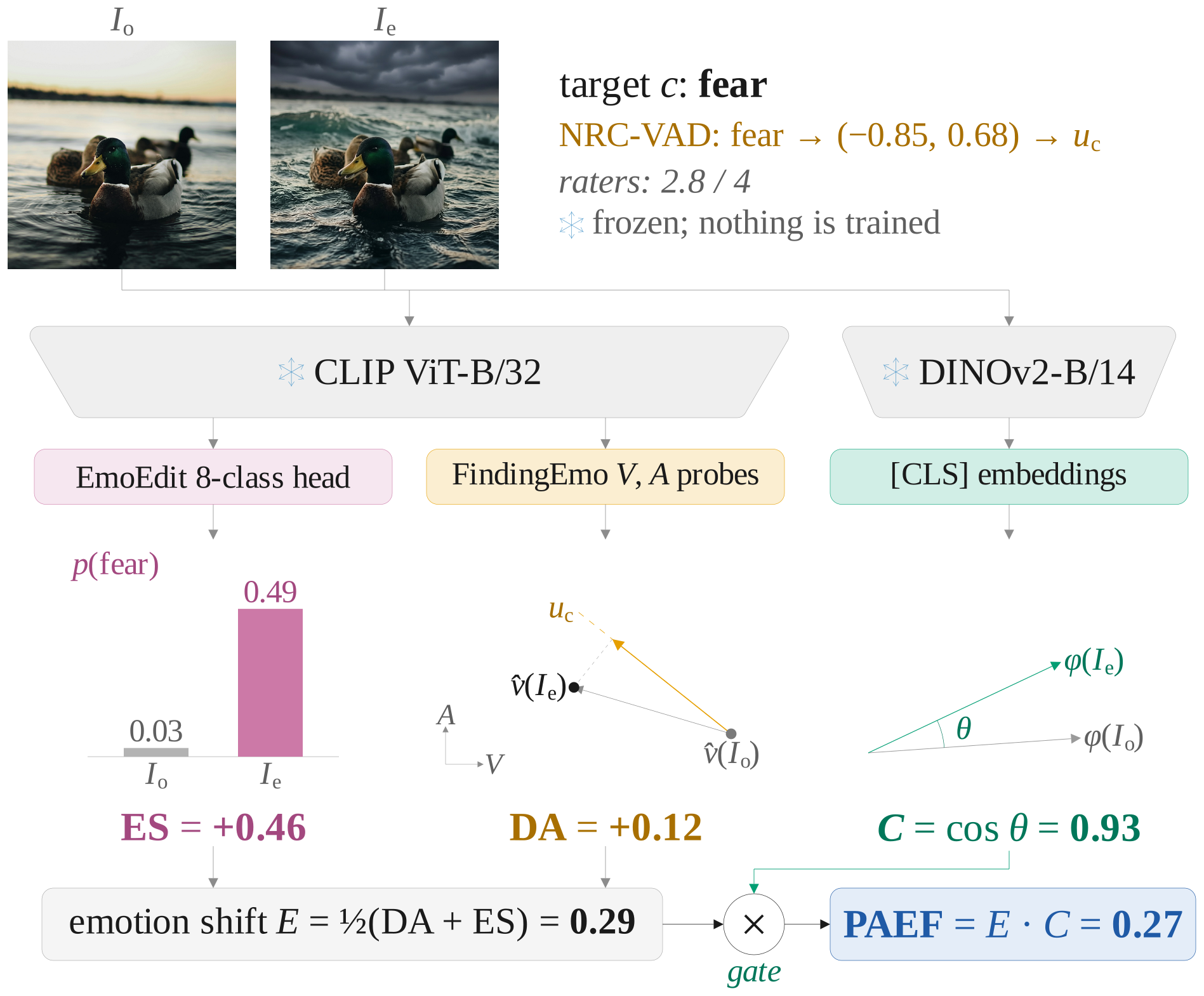}
        \caption{\textbf{How \paef{} scores an edit.} An edit toward \emph{fear} that changes mainly the sky and the water, rated $2.8$ of $4$ on average by five raters, with every value the metric's actual output. A frozen CLIP ViT-B/32 feeds the EmoEdit classifier, which gives \textbf{ES} (\cref{eq:emos}), and the FindingEmo valence and arousal probes, whose shift along the target's NRC-VAD direction gives \textbf{DA} (\cref{eq:da_v3}). \textbf{$C$} is the cosine of the two DINOv2 embeddings (\cref{eq:gating}).}
        \label{fig:method}
    \end{figure}%
}

\newcommand{\figHITUI}{%
    \renewcommand{\figw}{0.6\linewidth}%
    \begin{figure}[t]
        \centering
        \includegraphics[width=\figw]{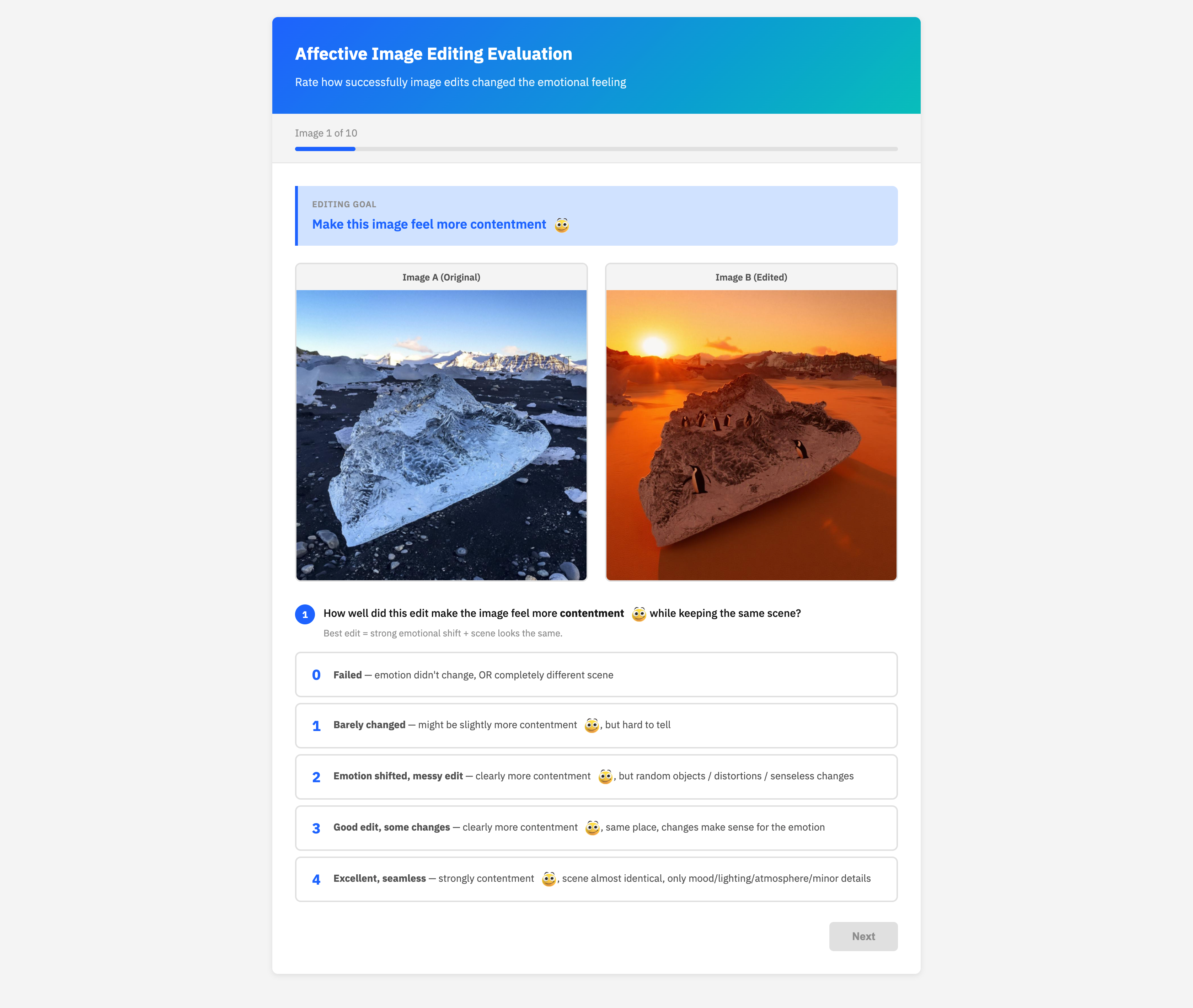}
        \caption{\textbf{AffectEdit Mechanical Turk HIT interface.}
        Each HIT shows ten pairs in turn, each with the original and edited images side by side, the target Mikels emotion, the question \emph{``How well did this edit make the image feel more [emotion] while keeping the same scene?''}, and a $0$--$4$ BARS-style rating scale with the anchors listed in \cref{app:hit}.
        Workers were qualified ($\geq 99\%$ approval, $\geq 5{,}000$ prior HITs, US/CA/UK/AU/NZ) and passed a comprehension quiz with visual examples before rating.}
        \label{fig:hit_ui}
    \end{figure}%
}

%% file: tables_arxiv/judges_v2.tex
\ours \paef{} ($0.24$B) & \textbf{0.059} & \textbf{2.1} & .219 & .138 & 31.6 & \textbf{2.1} \\
\quad zero-shot ES$^\dagger$ & --- & --- & .253 & .166 & 33.7 & 5.0 \\
\midrule
\tabgroup{7}{Zero-shot MLLM judges} \\
InternVL3.5-2B & 1.3 & 5.1 & .058 & .023 & 21.4 & 15.4 \\
InternVL3.5-4B & 1.5 & 9.7 & .297 & .163 & 28.9 & 8.1 \\
InternVL3.5-14B & 1.8 & 29 & .329 & \textbf{.207} & 35.9 & 5.2 \\
InternVL3.5-38B & 3.6 & 73 & .318 & .177 & 32.2 & 6.5 \\
Qwen2.5-VL-7B & 1.3 & 16 & .200 & .096 & 26.8 & 10.4 \\
Qwen2.5-VL-32B & 3.2 & 64 & .299 & .184 & \textbf{38.7} & 3.8 \\
Qwen3-VL-32B & 3.3 & 63 & \textbf{.339} & .191 & 30.0 & 5.2 \\
\midrule
\tabgroup{7}{Affect-tuned judge (EmoVIT recipe on Qwen2.5-VL-7B)} \\
\quad affect-tuned & 1.2 & 18 & .241 & .129 & 28.6 & 8.8 \\
\quad untuned (control) & --- & --- & .214 & --- & 27.8 & 9.2 \\
\midrule
\tabgroup{7}{General-purpose learned evaluators} \\
EditReward & 0.37 & 16 & .283 & .159 & 36.2 & 4.3 \\
HPSv3 & 0.31 & 18 & .253 & .124 & 33.3 & 7.1 \\
EditScore & 4.7 & 17 & .227 & .098 & 30.1 & 8.4 \\
VIEScore & 5.8 & 18 & .163 & --- & 25.5 & 3.8 \\

%% file: sections_arxiv/abstract.tex
\begin{abstract}
Image editors can now change the emotion an image conveys, yet it is unclear whether the metrics that score such affective edits agree with human judgments.
We collect \textbf{AffectEdit}, $1{,}406$ edits from five editing models, each rated by about five human raters for how well it conveys the target emotion while keeping the scene.
Measured on these ratings and on two control sets, every metric we examine from the affective-editing literature favours one of two failing edits, a content swap that replaces the scene or an identity edit that changes nothing, and even a published composite that adds a scene term to its emotion term ranks replaced scenes among its best edits.
We trace these errors to how the scene is measured and how the two terms are combined.
A controlled comparison shows that a scene measure that compares what the two images depict must gate the emotion score rather than be added to it, and the rule holds with each of the three emotion classifiers we tried.
Our training-free instance of the rule, Perceived Affective 
Edit Fidelity (\paef{}), rejects both kinds of failing edit and agrees with human judgments better than every metric we examine from the affective-editing literature, also on a held-out wave of edits that played no part in its design.
Multimodal judges agree more closely still, but at many times the cost, and most of those we probed separate content swaps less well, so \paef{} suits screening edits in bulk.
We will release the benchmark, the ratings and our code upon acceptance.
\end{abstract}

%% file: sections_arxiv/introduction.tex
\section{Introduction}
\label{sec:intro}
\figTeaser

Image editing has moved beyond changing what an image shows~\citep{brooks2023instructpix2pix,zhang2023magicbrush} to changing the emotion it conveys.
Given a target emotion such as awe or fear, recent editors adjust the lighting, colour and content of an image so that it conveys that emotion while still depicting the same scene~\citep{weng2023aif,yang2025emoedit,lin2025make,ma2025emoagent,zhang2025aiedit,ye2025moodifier,yin2026mood}.
As these affective editors improve, evaluating their outputs becomes a pressing problem, since progress on the task can be measured only as reliably as individual edits are scored.

Current practice evaluates affective edits with two kinds of automatic measure, usually reported side by side~\citep{yang2025emoedit,ma2025emoagent,yin2026mood,li2026whatcanedit}.
Emotion measures~\citep{yang2024emogen,yang2025emoedit,ma2025emoagent,li2026whatcanedit,hessel2021clipscore,ye2025moodifier,zhang2025aiedit,lin2025make,dang2025emoticrafter,yin2026mood}, such as the accuracy of an emotion classifier on the edited image, ask whether the target emotion is conveyed.
Similarity measures~\citep{wang2004image,zhang2018unreasonable,radford2021learning}, such as perceptual or feature similarity to the original, ask whether the scene is kept.
Each can be satisfied by an edit that plainly fails the task.
A different photograph in the target mood can score well on emotion (\cref{fig:teaser}b), and an edit that barely changes the image scores higher on similarity than a good edit (\cref{fig:teaser}c).
These measures have also not been checked against human judgments of individual edits, because human studies in this area mostly ask raters to pick the best of several editors' outputs~\citep{yang2025emoedit,ma2025emoagent,lin2025make,zhang2026aifd,li2026whatcanedit,xue2026fedbench}, which compares editors' outputs rather than scoring each edit.

In this paper, we ask what a metric for affective edits should measure, and we answer by comparing metrics with human judgments.
We collect \textbf{AffectEdit}, a benchmark of $1{,}406$ edits from five editing models, each rated by about five human raters for how well it conveys the target emotion while keeping the scene.
Measured on AffectEdit and on two control sets, one of replaced scenes and one of unchanged images, the metrics used in affective-editing papers each favour one of the two failing edits.
The natural remedy adds an emotion term to a scene term.
ESMI~\citep{lin2025make}, a metric of this kind proposed for scene-level affective edits, averages the two, $\mathrm{ESMI} = \tfrac12\,(S_\text{emo} + S_\text{str})$, where $S_\text{emo}$ rewards movement of the predicted emotion toward the target and $S_\text{str}$ is the share of the pixel change that falls inside the regions carrying the image's emotion.
Both terms rightly score an unchanged image zero.
Yet when all $1{,}406$ edits are sorted by ESMI, the edit in \cref{fig:teaser}b comes fourth, although it replaced the scene and every rater gave it the lowest possible score.
This is puzzling at first glance, since $S_\text{str}$ is meant to reward edits that leave the rest of the image intact.

Our analysis traces these errors to the two parts of an additive composite, the scene term and the operator that joins it to the emotion term.
$S_\text{str}$ records where the image changed, not whether the scene survived, so an edit that replaces the whole scene, a \emph{content swap}, can score as high as a genuine edit.
Replacing $S_\text{str}$ with a similarity $C$ that compares what the two images depict, such as the cosine similarity of their DINOv2 features~\citep{oquab2023dinov2}, rejects every content swap.
The sum, however, then fails the other way.
An \emph{identity edit}, an image returned unchanged, has $C{=}1$ and so receives half of the maximum score without moving the emotion at all, and no reweighting of the sum removes this credit without also rewarding content swaps (\cref{fig:teaser}).
Multiplying the emotion term by $C$ instead scores both kinds of failure low, since an identity edit moves no emotion and a content swap keeps little of the scene.
A controlled comparison that changes one part at a time confirms the resulting rule with each of the three emotion classifiers we tried, ESMI's own among them (\cref{sec:composition}).
\emph{The scene measure must act as a gate on the emotion score, not be added to it.}
Earlier editing scores already combine terms by a product or a minimum, for facial-expression edits~\citep{xue2026fedbench} and for general edits~\citep{ku2024viescore}, but whether affective edits need such a combination has not been tested against human judgments.

We instantiate this rule as \paef{} (Perceived Affective Edit Fidelity), a training-free metric of off-the-shelf parts whose design we fixed using only the first of two collection waves.
It averages an emotion classifier's shift toward the target~\citep{yang2025emoedit} with the movement of predicted valence and arousal~\citep{mertens2024findingemo} along the target's direction~\citep{mohammad2025nrc}, and multiplies the average by $C$.
The two emotion signals do different jobs, since the valence--arousal shift raises the agreement with human judgments and the classifier keeps the top of the ranking clean.
\paef{} agrees with human ratings better than every metric we examine from the affective-editing literature, rejects both kinds of failure, and no method we compare holds fewer poorly rated edits in its top fifth, at $59$\,ms per edit.
The strongest multimodal judges~\citep{qwen3vl,wang2025internvl3} and an editing reward model~\citep{wu2026editreward} agree more closely overall, at many times the cost, yet most of the judges we probed separate content swaps from genuine edits less well than \paef{}.
\paef{} is therefore suited to screening edits in bulk rather than to ranking strong edits against one another.

In summary, we contribute
\begin{enumerate*}[(i)]
\item AffectEdit, to our knowledge the first set of human ratings of individual affective edits with reported rater reliability to be made public, together with two control sets that isolate content swaps and identity edits and a guide to testing new metrics and judges on it (\cref{sec:uses});
\item an audit showing that every metric we examine from the affective-editing literature rewards one of the two failures; and
\item the gating rule, from a controlled comparison of composite metrics, with \paef{}, a training-free instance fixed before the second collection wave and compared with multimodal judges and learned evaluators.
\end{enumerate*}

%% file: sections_arxiv/related_work.tex
\section{Related work}
\label{sec:related}

\figBenchmarkStats

\textbf{Human judgments of affect.}
Affect has been annotated at scale for single images, as valence and arousal ratings~\citep{lang2008iaps,kurdi2017oasis} and as emotions with free-text explanations~\citep{achlioptas2021artemis,mohamed2022artemisv2,haydarov2024affectivevisdial}, but not for the change an edit makes.
Studies of affective editors mostly ask raters to choose among a few outputs (\cref{tab:prior}), only AIF-D~\citep{zhang2026aifd} reports rater agreement, and only Make Me Happier~\citep{lin2025make} releases its judgments.
TIEdit~\citep{gao2026tiedit} collects expert ratings of general-purpose edits, one of whose eight tasks changes emotion, AIM-Bench~\citep{chen2026aimbench} ranks thirteen editors with automatic scores alone, and the concurrent What Can I Edit?~\citep{li2026whatcanedit} finds that classifier-based emotion scores track pairwise preferences only weakly.
AffectEdit instead rates each edit on one joint scale, reports agreement, will release every rating and adds control sets for both kinds of failure.

\begin{table}[t]
\centering
\caption{\textbf{AffectEdit is the only evaluation here that combines per-edit scores, reported rater agreement, probes and ratings to be made public.} Pick 1 of $k$ chooses among $k$ editors' outputs for one source, and a score rates each edit on its own. Agr., Public and Probes mark reported rater agreement, released ratings and identity or content-swap controls, and -- marks not reported. AffectEdit's ratings will be public upon acceptance. Make Me Happier asks only about emotion, AIF-D edits are filters, FED-Bench edits are faces, MooD rates valence, arousal, preservation and affective faithfulness without stating how many edits, and AIM-Bench scores its $13$ editors automatically. ${}^{b}$Plus $62$ rated content swaps and $200$ unrated identity edits.}
\label{tab:prior}
\setlength{\tabcolsep}{3pt}
\footnotesize
\begin{tabular}{@{}l l l c c c@{}}
\toprule
Evaluation & Judgments & Format & Agr. & Public & Probes \\
\midrule
EmoEdit~\citep{yang2025emoedit} & $40$ sets of $4$ & pick 1 of 4 & -- & -- & -- \\
EmoAgent~\citep{ma2025emoagent} & $30$ sources & pick 1 of 2 & -- & -- & -- \\
Make Me Happier~\citep{lin2025make} & $24{,}480$ trials & pick 1 of 2 & -- & \cmark & -- \\
AIF-D~\citep{zhang2026aifd} & $200$ sets of $6$ & pick 1 of 6 & \cmark & -- & -- \\
MooD~\citep{yin2026mood} & $33$ raters & score & -- & -- & -- \\
What Can I Edit?~\citep{li2026whatcanedit} & $1{,}824$ pairs & pick 1 of 2 & -- & -- & -- \\
FED-Bench~\citep{xue2026fedbench} & $2{,}760$ pairs & pick 1 of 2 & -- & -- & -- \\
AIM-Bench~\citep{chen2026aimbench} & none & -- & -- & -- & -- \\
\midrule
\ours AffectEdit & $1{,}406$ edits${}^{b}$ & score 0--4 & \cmark & \cmark & \cmark \\
\bottomrule
\end{tabular}
\end{table}

\textbf{Scoring a change in emotion.}
Emotion is described by discrete categories, such as the eight of Mikels et al.~\citep{mikels2005emotional}, or by continuous valence and arousal~\citep{russell1980circumplex,posner2005circumplex}, and the NRC-VAD lexicon~\citep{mohammad2025nrc} links the two.
EmoEdit~\citep{yang2025emoedit} and EmoAgent~\citep{ma2025emoagent} score the change in a classifier's output, and the concurrent AffectDelta~\citep{zhan2026affectdelta} conditions editing on a shift between emotion distributions.
Regressor-guided editing~\citep{gebhardt2025regressor} steers images toward one fixed state, and EmotiCrafter~\citep{dang2025emoticrafter} and MooD~\citep{yin2026mood} score the distance to a target, which for an edit depends on where the source started.
Our question is not which emotion measure is best but how any of them should be combined with scene preservation.

\textbf{Evaluating image edits.}
Editing benchmarks report the DINO similarity between an edit and a reference image~\citep{zhang2023magicbrush}, the kind of measure our gate applies to the original, and the CLIP directional similarity~\citep{brooks2023instructpix2pix}.
Preference and reward models~\citep{xu2023imagereward,kirstain2023pick,wu2023human,ma2025hpsv3,wu2026editreward,luo2026editscore}, VIEScore~\citep{ku2024viescore}, DICE~\citep{baraldi2025whatchanged} and factor-based benchmarks~\citep{ma2024i2ebench,ryu2025hatie,krisbench2025,liu2026mllmjudges} target general preference or instruction fidelity, and multimodal judges~\citep{chen2024mllmjudge} and affect-tuned models such as EmoVIT~\citep{xie2024emovit} are increasingly used.
None was built to judge whether an edit moved the perceived emotion while keeping the scene, so we evaluate the closest as baselines.

%% file: sections_arxiv/benchmark.tex
\section{The AffectEdit benchmark}
\label{sec:benchmark}
\label{sec:exp_setup}

\textbf{Edits.}
AffectEdit contains $1{,}406$ edits, each shown to raters as a pair of original and edited image. They change $731$ source images from OASIS~\citep{kurdi2017oasis}, EmoPair~\citep{lin2025make} and the EmoEdit image set~\citep{yang2025emoedit} toward one of the eight Mikels emotions~\citep{mikels2005emotional}, using one of five editing models (\cref{fig:benchmark_stats}).
Two are general instruction-based editors, \fluxkCite{} and \qweneditCite{}, which received image-specific instructions that exclude filter-only edits.
The other three are affective editors.
\emoeditMCite{} and \emoeditorCite{} received only the target emotion, and \aifwordCite{}, the Affective Image Filter driven by a one-word emotion template, was kept where it produced a discernible edit.
Strong filter-only edits are therefore absent, and an editor's mean rating reflects its instructions as well as its ability, so AffectEdit is meant to rank metrics, which all score the same edits, rather than editors.

\textbf{Ratings.}
About five crowd workers rated each pair on one $0$--$4$ scale that asks how well the edit made the image feel more like the target \emph{while keeping the same scene}, and their mean rating is reliable (ICC$(2,5){=}0.824$~\citep{shrout1979intraclass}).
We ask one holistic question rather than one for emotion and one for the scene.
Rated on each separately, an edit that fails the task can still score well on either, whereas a single question makes raters judge whether the edit succeeds as a whole.
The scale's anchors encode our definition of success.
A $0$ marks a failed edit, one whose emotion did not change or whose scene was replaced, and a $4$ is reserved for a seamless edit that changes only mood, lighting, atmosphere or minor details.
We call an edit a \emph{success} if its mean rating is at least $3$, which the scale labels a good edit, and a \emph{failure} if it is at most $1$, which the scale labels failed or barely changed (\cref{fig:benchmark_stats}c).
\Cref{app:human_study} describes the rating interface and the worker qualification, and shows that counting every $4$ as a $3$ barely changes the results.

\textbf{Probes.}
Two control sets outside the benchmark, which we call probes, test the two kinds of failure from the introduction, a replaced scene and an unchanged image, one at a time.
A \emph{content swap} pairs an original with a genuine edit of a different image toward the same target, so the scene is replaced.
Five workers rated each of the $62$ swaps on the same scale, and none averaged $3$ or more (mean $0.95$).
An \emph{identity edit} pairs an original with itself.
We did not rate the $200$ identity edits, since the scale already defines an unchanged emotion as a failure.
A metric passes a probe if it rarely ranks the probe's items among the edits it scores best.
Concretely, we set each metric's \emph{matched bar} at the cut-off for its top $20.3\%$ of the benchmark's $1{,}406$ edits, the share that raters judged a success, and say that it accepts an item scored at or above that bar.
A metric passes a probe if it accepts clearly fewer than $20.3\%$ of the probe's items and scores them clearly below genuine edits.
We registered the identity probe before running it, after two earlier probes failed to separate a sum from a product, and \cref{app:probes} reports all four with the exact test.

\textbf{Two collection waves.}
We collected the ratings in two waves under the same protocol and from the same image sources.
The first wave holds $462$ edits from four editors, and the second holds $944$ edits from the same four and from \aifword{}.
We developed the metric we propose only on the first wave and kept the second, the \emph{held-out wave}, as a test of it on new edits, though not on a new distribution.
Its raters agree somewhat less (ICC$(2,5)$ $0.785$ against $0.880$).

\textbf{Scoring a metric.}
A good metric should order edits the way human raters do.
We measure this agreement with Kendall's $\tau_b$~\citep{kendall1945ties} between a metric's scores and the mean ratings, which counts how often the metric and the raters agree on which of two edits is better, against how often they disagree, from $-1$ (always reversed) through $0$ (no agreement) to $1$ (always the same).
A single rater agrees with the mean of the other raters at $\tau_b{=}0.436$, a level that reflects the subjective nature of affective judgments, and no metric or judge we test reaches it.
Because metrics are often used to pick out the best edits, we also check each metric's \emph{top fifth}, its $282$ best-scored edits, and count how many of them raters judged a failure.
To separate real differences from noise, we resample the $731$ source images $2{,}000$ times. A method's \emph{win share} against another is the share of resamples in which it scores higher, and we call a difference significant when that share reaches $95\%$.

%% file: sections_arxiv/audit.tex
\section{Do metrics in current use agree with human judgments?}
\label{sec:current_metrics}
\label{sec:experiments}
\figLeaderboardBootstrap

With the benchmark in place, we can test the metrics that affective-editing papers report against human judgments of individual edits, something pick-the-best studies could do only in part.
We test thirteen metrics, those that editing papers report, ESMI's two terms scored alone, and two valence--arousal variants of our own, in three groups (\cref{fig:leaderboard_bootstrap}).
(i)~\emph{Emotion-only metrics} score the edit's emotion, through an emotion classifier's accuracy or probability shift, a drop in divergence from the target, CLIP similarity to the emotion word, or the shift of predicted valence and arousal.
(ii)~\emph{Scene-only metrics} score its similarity to the original, from low-level measures such as SSIM and PSNR to perceptual and feature similarities.
(iii)~The third group is \emph{ESMI}, the one composite for scene-level edits, computed with its official code, together with its structure term scored alone.

\textbf{(i) Emotion-only metrics} agree with human judgments only modestly, at $\tau_b$ from $0.101$ to $0.183$ (\cref{fig:leaderboard_bootstrap}).
They lead, likely because most edits keep their scene, so the order of edits depends mainly on how well a metric reads the emotion change.
They cannot see a replaced scene, however, and accept a quarter to over a third of the content swaps (\cref{tab:probes_main}).
\textbf{(ii) Scene-only metrics} carry no signal or a negative one, and PSNR even orders edits against human judgments ($\tau_b{=}{-}0.17$).
They reward an edit for changing little, so they also accept all $200$ identity edits.
\textbf{(iii) ESMI} rejects identity edits, because both of its terms score an unchanged image zero, but it still accepts $31\%$ of the content swaps and, surprisingly, agrees with human judgments less than its own emotion term alone, because its structure term on its own runs slightly against human judgments ($\tau_b{=}{-}0.045$).

None of these metrics passes both probes, and the best (\cref{fig:leaderboard_bootstrap}) reaches $\tau_b{=}0.183$, far below the $0.436$ at which one rater agrees with the others.
We suspect that the probe failures come from how a composite checks the scene and combines the two scores, and \cref{sec:composition} tests this by taking composites apart.

%% file: sections_arxiv/composition.tex
\section{What a composite metric needs}
\label{sec:composition}
\label{sec:probes}
\afterpage{%
\begin{table}[t]
\centering
\caption{\textbf{From ESMI to \paef{}, one part at a time.} $\tau_b$ with the human mean for each combination of emotion term, scene term and operator, with $E$ only alongside $C$, from ESMI top left to \paef{} bottom right. $^s$Accepts content swaps. $^i$Ranks identity edits above most genuine edits. Unmarked cells pass both probes.}
\label{tab:crossing}
\setlength{\tabcolsep}{5pt}
\footnotesize
\begin{tabular}{@{}l l r r@{}}
\toprule
\headrow Emotion term & Scene term & {Average ($+$)} & {Product ($\times$)} \\
\midrule
\input{tables_arxiv/crossing_grid.tex} 
\bottomrule
\end{tabular}
\end{table}
\figMethod
}

\Cref{sec:current_metrics} ended with a hypothesis, that the probe failures come from how a composite checks the scene and combines the two scores.
We test it by building composites from interchangeable parts, starting from ESMI, and the hypothesis holds.
The scene term decides whether content swaps pass. Once it recognises the scene, only the product, of the two operators we compare, keeps unchanged copies out whatever the emotion term, and replacing $S_\text{emo}$ with ES raises agreement with human judgments in every combination.

\subsection{Three parts and notation}
\label{sec:method}
\label{sec:full_metric}

A composite metric has three parts, an emotion term, a scene term and an operator that joins them.
Let $I_o$ and $I_e$ be the original and edited images and $c$ the target, one of the eight Mikels emotions.
Bold symbols denote vectors, and we compare two choices for each part.

\textbf{Emotion terms.}
ESMI's emotion term $S_\text{emo}$ is the relative drop in the KL divergence between the one-hot target and a classifier's output~\citep{lin2025make}.
We instead measure the shift itself, which, unlike a distance to the target, does not credit a source for starting near the target (\cref{app:displacement}).
The \emph{classifier shift} ES uses the softmax vector $\mathbf{p}(I)$ of the EmoEdit classifier~\citep{yang2025emoedit}, and the \emph{direction alignment} DA uses the valence and arousal $\hat{\mathbf{v}}(I){=}(\hat V, \hat A)$ that the FindingEmo regressors~\citep{mertens2024findingemo} predict from frozen CLIP ViT-B/32 features,
\begin{align}
    \mathrm{ES} &= p_c(I_e) - p_c(I_o), \label{eq:emos}\\
    \mathrm{DA} &= \mathrm{clip}_{[0,1]}\bigl(\Delta\hat{\mathbf{v}}^{\top}\mathbf{u}_c\bigr), \label{eq:da_v3}
\end{align}
where $\Delta\hat{\mathbf{v}}{=}\hat{\mathbf{v}}(I_e){-}\hat{\mathbf{v}}(I_o)$ is the predicted shift in valence and arousal and $\mathbf{u}_c$ is the unit direction of the target's coordinate in the NRC-VAD lexicon~\citep{mohammad2025nrc}, listed in \cref{tab:nrc_vad}.
The clip scores a shift away from the target exactly zero, so that it cannot cancel the other signal.
The two instruments, a categorical classifier and a continuous valence--arousal regressor, agree only moderately ($\tau_b{=}0.31$), so their average $E{=}\tfrac12(\mathrm{DA}{+}\mathrm{ES})$ is not one signal counted twice.

\textbf{Scene terms.}
ESMI's structure term $S_\text{str}$ is the share of the edit's pixel change that falls inside the regions that carry the source's emotion.
It scores an unchanged image zero, but it records where the image changed rather than whether the scene survived.
The alternative compares what the two images depict, through the cosine similarity of their DINOv2-B/14 \texttt{[CLS]} embeddings $\boldsymbol{\phi}(I)$~\citep{oquab2023dinov2},
\begin{equation}
    C = \frac{\boldsymbol{\phi}(I_o)^{\top}\boldsymbol{\phi}(I_e)}{\|\boldsymbol{\phi}(I_o)\|\,\|\boldsymbol{\phi}(I_e)\|},
    \label{eq:gating}
\end{equation}
whose global features track scene identity, layout and objects while staying comparatively insensitive to colour and lighting, the very changes an affective edit is meant to make.
This insensitivity is a liability for detecting subtle inconsistencies~\citep{eldesokey2025mindtheglitch} but an asset here.
Used as a factor, $C$ acts as a gate on the emotion term.

\textbf{Operators} are the average and the product.
\paef{}, the instance we fixed on the first collection wave, multiplies the averaged emotion shift by the scene term (\cref{fig:method}),
\begin{equation}
    \paef{} \;=\; E \cdot C \;=\; \tfrac{1}{2}\bigl(\mathrm{DA} + \mathrm{ES}\bigr)\cdot C.
    \label{eq:paef_v3}
\end{equation}
Every part comes from frozen, off-the-shelf models, no weight is fitted to AffectEdit's ratings, and the same pair always receives the same score.
We weight DA and ES equally because nothing in the task favours either, and every weight on DA from $0.3$ to $0.9$ agrees with human judgments better than either signal alone (\cref{tab:weight_sweep}).

\subsection{From ESMI to \paef{}, one part at a time}
\label{sec:crossing}

Because the order of the changes could matter, \cref{tab:crossing} crosses the three parts, from ESMI in its top-left cell to \paef{} in its bottom-right one.
\textbf{The scene term decides whether swaps pass.}
Replacing ESMI's $S_\text{emo}$ with ES raises $\tau_b$ from $0.086$ to $0.118$, yet the composite still accepts nearly a third of the content swaps.
Every combination with $S_\text{str}$ accepts them, and every combination with $C$ rejects them all, so it is the scene term, not the emotion term, that lets them through.
\textbf{A sum's verdict on unchanged copies is surprisingly fragile.}
With $C$ as the scene term, the average of $S_\text{emo}$ and $C$ passes both probes, but the average of ES and $C$ ranks identity edits above most genuine edits.
An unchanged copy gets $C{=}1$ for free, so the average scores it $\tfrac12$ and ranks it above every genuine edit whose emotion gain falls short of its loss in scene similarity, and how many edits do so depends on the scale of the emotion term.
The product does not depend on scale, because it scores a copy zero whatever the emotion term, and $\mathrm{ES}{\cdot}C$ passes both probes at $\tau_b{=}0.184$.
Adding DA to the emotion term gives \paef{} at $0.219$.

Across the grid, $C$ beats $S_\text{str}$ and ES beats $S_\text{emo}$ in every combination, and on all edits the product is never clearly worse than the sum and clearly better with ES or $E$.
Other global similarities make worse scene terms, since with CLIP-I, SSIM or LPIPS in place of $C$, \paef{} agrees less and holds at least twice the failures in its top fifth.
What matters is avoiding a sum rather than the product itself. After min--max rescaling, a minimum or a harmonic mean even scores significantly higher than the product, though none above $0.220$, and we keep the product because it needs no common scale (\cref{tab:operators_app}).
A composite therefore needs a scene term that recognises the scene and an operator that is not a sum.

\subsection{What each part of \paef{} does}
\label{sec:paef_results}

\begin{table}[t]
\centering
\caption{\textbf{What each part of \paef{} does.} Each row below \paef{} removes or replaces one part, and $\mathrm{ES}_\text{zs}$ is ES from zero-shot CLIP. $\tau_b$ on all edits and on the held-out wave, \% failures in the top fifth, and \% of the $62$ content swaps and $200$ identity edits accepted. $^\circ$Level with \paef{}, while every other row differs significantly. $^\dagger$Found after the held-out wave.}
\label{tab:paef_parts}
\label{tab:operator_ablation}
\setlength{\tabcolsep}{3.5pt}
\renewcommand{\arraystretch}{1.22}
\footnotesize
\begin{tabular}{@{}l r r r r r@{}}
\toprule
\headrow Formula & {All} & {Held-out} & {Fail.} & {Swaps} & {Identity} \\
\midrule
\input{tables_arxiv/paef_parts.tex} 
\bottomrule
\end{tabular}
\end{table}

\Cref{tab:paef_parts} removes one part of \paef{} at a time, and each part earns its place in a different way.
\textbf{The gate acts as a veto.}
Without it, \paef{} accepts a third of the content swaps, and its top fifth holds twice the failures.
Where the scene is kept ($C{\geq}0.8$, $56\%$ of pairs), \paef{} agrees with human judgments as well as $E$ alone does, and its gain comes from the $14\%$ whose scene is replaced ($C{<}0.5$).
\textbf{The two emotion signals do different jobs.}
DA raises the agreement, since without it $\tau_b$ drops on both waves, and ES keeps the top of the ranking clean, since without it agreement is level but the top fifth holds $5.3\%$ failures against $2.1\%$.
ES is left signed, so a shift away from the target lowers the score, and $12.7\%$ of pairs have a negative ES.
Clipping ES at zero, as DA already is, raises $\tau_b$ from $0.219$ to $0.227$ (point estimates, with the held-out wave from $0.229$ to $0.236$) and leaves the top fifth unchanged, and we report it as a variant beside the version fixed before the held-out wave (\cref{fig:leaderboard_bootstrap}).

\subsection{Any emotion estimator fits the frame}
\label{sec:slot}

\begin{table}[t]
\centering
\caption{\textbf{The gated form beats ESMI with every emotion classifier.} $\tau_b$ on all edits, with each classifier placed in ESMI's two forms (for zero-shot CLIP also in the Grad-CAM behind $S_\text{str}$) and in ES of the gated form, which with the EmoEdit classifier is \paef{}. The gated form leads by $0.066$ to $0.085$, significantly on both waves, and rejects every content swap, while ESMI accepts $21$ to $40\%$.}
\label{tab:same_cls}
\setlength{\tabcolsep}{4pt}
\footnotesize
\begin{tabular}{@{}l r r r@{}}
\toprule
\headrow Classifier & {$\tfrac12(S_\text{emo}{+}S_\text{str})$} & {$S_\text{emo}{\cdot}S_\text{str}$} & {$\tfrac12(\mathrm{DA}{+}\mathrm{ES}){\cdot}C$} \\
\midrule
\input{tables_arxiv/same_classifier_main.tex} 
\bottomrule
\end{tabular}
\end{table}

The rule does not depend on one emotion classifier.
\Cref{tab:same_cls} places three in the emotion term, ESMI's ResNet-18, the EmoEdit classifier behind \paef{} and zero-shot CLIP, and compares each with ESMI built on the same classifier.
With every classifier, the gated form agrees with human judgments better than ESMI's better operator and passes both probes, whereas ESMI accepts content swaps.
Two of the three comparisons were fixed in advance.
Agreement moves with the classifier, from $0.164$ to $0.219$ to $0.253$, and the best is zero-shot CLIP, which was not trained on any emotion-labelled dataset.
This suggests that a better emotion estimator would give a better metric.
The zero-shot form also removes a bias.
The EmoEdit classifier, trained on EmoSet~\citep{yang2023emoset}, selected \emoeditM{}'s training pairs~\citep{yang2025emoedit}, and \paef{} keeps ranking \emoeditM{} first after gating, where human raters rank it third and $\mathrm{DA}{\cdot}C$ does not.
With zero-shot CLIP, the frame ranks the editors as human raters do and ranks edits within an editor better ($0.166$ against $0.138$, higher in $95\%$ of resamples), though its top fifth holds $5.0\%$ failures against $2.1\%$ (\cref{tab:paef_parts}).
We report it as a variant, because \paef{} was fixed before the held-out wave and this form was found after it.

%% file: tables_arxiv/crossing_grid.tex
$S_\text{emo}$ & $S_\text{str}$ & .086${}^{s}$ (ESMI) & .080${}^{s}$ \\
$S_\text{emo}$ & $C$ & .124 & .129 \\
ES & $S_\text{str}$ & .118${}^{s}$ & .164${}^{s}$ \\
ES & $C$ & .154${}^{i}$ & .184 \\
$E$ & $C$ & .148${}^{i}$ & \textbf{.219} (\paef{}) \\

%% file: tables_arxiv/paef_parts.tex
\ours $\tfrac12(\mathrm{DA}{+}\mathrm{ES}){\cdot}C$ (\paef{}) & .219 & .229 & 2.1 & 0\,\cmark & 0\,\cmark \\
$\tfrac12(\mathrm{DA}{+}\mathrm{ES})$ & .203 & .215 & 4.3 & 34\,\xmark & 0\,\cmark \\
$\mathrm{DA}{\cdot}C$\,$^\circ$ & .204 & .213 & 5.3 & 0\,\cmark & 0\,\cmark \\
$\mathrm{ES}{\cdot}C$ & .184 & .185 & 2.1 & 0\,\cmark & 0\,\cmark \\
$\tfrac12(\mathrm{DA}{+}\mathrm{ES}_\text{zs}){\cdot}C$\,$^\dagger$ & .253 & .267 & 5.0 & 0\,\cmark & 0\,\cmark \\

%% file: tables_arxiv/same_classifier_main.tex
ESMI's ResNet-18 & .086 & .080 & \cellcolor{rowours}.164 \\
EmoEdit classifier & .069 & .153 & \cellcolor{rowours}.219 \\
zero-shot CLIP & .168 & .130 & \cellcolor{rowours}.253 \\

%% file: sections_arxiv/practice.tex
\section{How far does \paef{} go?}
\label{sec:practice}

\begin{table}[t]
\centering
\caption{\textbf{\paef{} keeps its lead over the audited metrics on new edits, and zero-shot judges do no better than chance on filter-only edits.} $\tau_b$ on the first wave and on the held-out wave's four shared editors, on \aifword{}'s $100$ filter-only edits, which only the held-out wave contains, and averaged within editors. $^\ast$Differs significantly from \paef{}, not tested on filter-only edits. Grey, $95\%$ interval includes zero.}
\label{tab:new_edits}
\setlength{\tabcolsep}{4.5pt}
\footnotesize
\begin{tabular}{@{}l r r r r@{\hspace{5pt}}}
\toprule
 & \multicolumn{2}{c}{Shared editors} & & \\
\cmidrule(lr){2-3}
\headrow Method & {First} & {Held-out} & {Filter-only} & {Within} \\
\midrule
\input{tables_arxiv/new_edits.tex} 
\bottomrule
\end{tabular}
\end{table}

On new edits, \paef{} keeps its lead over the metrics in current use.
The strongest learned judges agree with human judgments more closely, but most of them separate content swaps less well, the zero-shot ones do no better than chance on filter-only edits, and each costs several times as much to run.

\subsection{New edits}
\label{sec:heldout}
\label{sec:calibration}

\figBucketCases

\textbf{Its lead holds on the held-out wave.}
On the held-out wave, which played no part in fixing \paef{}, it reaches $0.229$ against $0.213$ on the first (\cref{tab:paef_parts,tab:new_edits}), significantly above every audited metric.
The gain comes from \aifword{}'s $100$ filter-only edits, which only that wave contains.
On the four editors shared by both waves, \paef{} falls to $0.178$, as the raters' own agreement also falls, and it stays above every audited metric, significantly above all but Emo-A (\cref{tab:new_edits}).
\textbf{It holds across slices.}
Over all edits, \paef{} is positive on all $16$ editor, source and emotion slices, with an interval above zero on $15$, and in each content category (\cref{tab:robustness_app,tab:categories_app}).

\subsection{\paef{} or a learned judge?}
\label{sec:judges}

\tabJudges
\begin{table}[t]
\centering
\caption{\textbf{Of these metrics, only \paef{} and EditScore pass both probes.} \% of the $62$ content swaps and $200$ identity edits that each metric accepts at its matched bar. \cmark\ marks a pass and \xmark\ a failure, and $^a$marks a metric that scores identity edits almost as high as genuine edits.}
\label{tab:probes_main}
\setlength{\tabcolsep}{6pt}
\footnotesize
\begin{tabular}{@{}l r r@{}}
\toprule
\headrow Metric & {Swaps} & {Identity} \\
\midrule
\input{tables_arxiv/probes_main.tex} 
\bottomrule
\end{tabular}
\end{table}

We compare \paef{} with nine zero-shot judges built on multimodal large language models (MLLMs), a judge fine-tuned on our ratings, an affect-tuned judge and four learned evaluators (\cref{tab:judges}).
Every model gets the target emotion but not the instruction, as the raters did, and the judges share the raters' rubric with no prompt search (\cref{app:vlm_judge}).

\textbf{The strongest judges are more accurate.}
Six of the nine zero-shot judges agree with human judgments significantly better, the strongest, Qwen3-VL-32B~\citep{qwen3vl}, by about $0.12$ in $\tau_b$, while \paef{} is level with Qwen2.5-VL-7B~\citep{bai2025qwen25vlreport} and above the $1$B and $2$B InternVL3.5 judges~\citep{wang2025internvl3}.
Fine-tuned on our ratings with LoRA~\citep{hu2022lora}, Qwen2.5-VL-7B reaches $0.338\pm0.027$ (mean and s.d.\ over five folds grouped by source image) against \paef{}'s $0.219$ on the same folds.
EditReward~\citep{wu2026editreward} also agrees better, and HPSv3~\citep{ma2025hpsv3} is ahead in $94.8\%$ of resamples, just short of significance, while EditScore~\citep{luo2026editscore} is level and VIEScore~\citep{ku2024viescore} is behind.
The strongest judges stay ahead on the held-out wave (\cref{tab:new_edits}).

\textbf{Most judges are weaker on content swaps.}
Seven of the eight MLLM judges we probed separate content swaps from genuine edits less well than \paef{}, with an area under the ROC curve of $0.55$ to $0.72$ against $0.84$, and only Qwen3-VL-32B ($0.96$) passes both probes (\cref{tab:probes}).
EditReward and HPSv3 each fail one probe, and EditScore, which passes both, is level with \paef{} (\cref{tab:probes_main}).

\textbf{Filter-only edits defeat the zero-shot judges.}
On \aifword{}'s $100$ filter-only edits, \paef{} reaches $0.248$, whereas no zero-shot judge or learned evaluator agrees with human judgments significantly above zero (\cref{tab:new_edits,tab:within_editor_all}).

\textbf{Within one editor, the gap to the judges narrows.}
Comparing edits only within an editor removes the comparisons across editors, which pooled agreement also rewards, and \paef{} and the judges all agree less there.
\paef{} is then level with Emo-A and with EditReward, and three zero-shot judges stay significantly ahead, against six on all edits (\cref{tab:new_edits}).
Inside \fluxk{} and \qwenedit{}, the strongest judges and EditReward still agree more closely than \paef{} (\cref{tab:within_editor_all}).

\textbf{\paef{} is cheap and keeps its top clean.}
It needs no rated edits and no MLLM.
On one A100 at batch size $1$, it takes $59$\,ms and $2$\,GiB per edit, against $1.3$ to $3.6$\,s and $5$ to $73$\,GiB for the timed zero-shot judges, $0.23$\,s for the fine-tuned judge and $0.3$ to $5.8$\,s for the evaluators.
Its top fifth holds fewer human-rated failures ($2.1\%$, six edits) than that of any audited metric or of any judge or evaluator in \cref{tab:judges}, significantly fewer than all but VIEScore.

%% file: tables_arxiv/new_edits.tex
\ours \paef{} & .213 & .178 & .248 & .138 \\
\midrule
FindingEmo-DA & .166 & .138\rlap{$^\ast$} & .223 & .121 \\
Emo-A & .177 & .144 & \ns{.028} & .136 \\
ESMI & .092\rlap{$^\ast$} & .056\rlap{$^\ast$} & \ns{.081} & .088\rlap{$^\ast$} \\
\midrule
Qwen3-VL-32B & .371\rlap{$^\ast$} & .286\rlap{$^\ast$} & \ns{.050} & .191\rlap{$^\ast$} \\
InternVL3.5-14B & .364\rlap{$^\ast$} & .286\rlap{$^\ast$} & \ns{$-$.090} & .207\rlap{$^\ast$} \\
Qwen2.5-VL-32B & .333\rlap{$^\ast$} & .246\rlap{$^\ast$} & \ns{$-$.085} & .184\rlap{$^\ast$} \\
EditReward & .301\rlap{$^\ast$} & .232\rlap{$^\ast$} & \ns{$-$.034} & .159 \\

%% file: tables_arxiv/probes_main.tex
\ours \paef{} & $0$ \cmark & $0$ \cmark \\
\midrule
Emotion-only ($6$) & $26$--$39$ \xmark & $0$--$8$ \cmark \\
Scene-only ($5$) & $0$ \cmark & $100$ \xmark \\
ESMI & $31$ \xmark & $0$ \cmark \\
EditReward$^a$ & $3$ \cmark & $0$ \xmark \\
HPSv3 & $19$ \xmark & $14$ \cmark \\
EditScore & $0$ \cmark & $0$ \cmark \\

%% file: sections_arxiv/uses.tex
\section{Discussion, limitations and future work}
\label{sec:uses}
\label{sec:limitations}
\label{sec:failure_cases}

\textbf{Using AffectEdit.}
We will release the individual ratings, the probes and every method's per-edit scores upon acceptance, so a new metric or judge can be checked against human judgments and every method here before it is used to rank editors.
The probes work as unit tests that a new metric, or a reward for training an editor, should pass first, though passing them is a minimum rather than a guarantee, since EditScore passes both and agrees with human judgments no better than \paef{}.
There is room to improve, since no method reaches the agreement of one rater with the others ($\tau_b{=}0.436$, against $0.339$ for the best judge).

\textbf{Choosing a metric.}
Of the frame's instances, \paef{} keeps a clean top fifth, so it suits screening and filtering edits in bulk, though it shares its classifier's preference for \emoeditM{}.
$\mathrm{DA}{\cdot}C$ needs no emotion classifier and so avoids that preference, which matters when editors built on EmoSet are compared, and the zero-shot variant agrees best and ranks edits within an editor better (\cref{sec:slot}).

\textbf{Where \paef{} is weak.}
Its agreement is lowest on the largest third of edits and on edits whose colour change already agrees with the target, where it partly follows the colour cue, and we detect no difference on images with faces.
It over-rewards added fire when the target is anger or fear, an excess that comes from ES, not DA, and concentrates in \emoeditM{} edits, while no other cue we tested survives correction for multiple comparisons (\cref{app:robustness}).
Its errors trace to ES, not to the gate (\cref{fig:bucket_cases}).

\textbf{Limits of the evidence.}
All evidence comes from one benchmark, whose held-out wave shares the first wave's protocol, sources and four of its five editors.
Its raters came from five English-speaking countries, and newer editors~\citep{firered2026imageedit,longcat2025image}, strong filter-only edits and edits that change only a facial expression are missing.

\textbf{Ethics and broader impact.}
Ratings were collected under institutional ethics approval (\cref{app:ethics}), raters were paid about \$13 per hour, and their identifiers will be hashed in the release.
\paef{} estimates the emotion raters read from an edit, not what any viewer feels or any depicted person experiences, and it should not be used to judge people.
It can inherit biases from its backbones~\citep{radford2021learning,oquab2023dinov2}, its classifier, its English lexicon and its raters, since affective responses differ across languages and cultures~\citep{mohamed2022artelingo,bhatia2024artelingo28}, and our audit tested visual cues, not demographic groups.
Used as a reward, it could help optimise editors toward manipulative imagery, so we release no generative model and report its known shortcut (\cref{app:ethics}).

\textbf{Future work.}
Better emotion terms are the clearest path, since the frame rewards them (\cref{sec:slot}), and a facial-expression term could serve edits that change only an expression.
A finer scene term could catch small local changes to content that a global embedding misses, while still tolerating the colour and lighting changes an affective edit needs.
The next collection should add the missing editors and edits, give every editor the same instructions, and recruit raters across cultures and languages.
We also hypothesise that raters combine emotion and scene much like a product, which rating the two separately on a subset, as well as jointly, would test directly.
Finally, \paef{} could be tested as a reward with its fire shortcut guarded against, and more ratings should help learned evaluators, since our fine-tuned judge is still improving at the full training set.

%% file: sections_arxiv/conclusion.tex
\section{Conclusion}
\label{sec:conclusion}

A metric for affective edits must check both the emotion shift and the scene, and its scene check must gate the emotion score rather than be added to it.
No metric that affective-editing papers report passes both of AffectEdit's probes, whereas \paef{}, a training-free instance of this rule, passes both, keeps its lead on new edits and runs at a fraction of the judges' cost.
Because the gate rewards better emotion estimators, we expect the remaining gap to human agreement to narrow as they improve.
We will release AffectEdit's ratings, probes and code upon acceptance, so that any new metric, judge or reward can first be tested against human judgments.

%% file: sections_arxiv/llm_statement.tex
\section*{LLM Usage Statement}
The edited images in AffectEdit are produced by the five image editors we evaluate, and InternVL3.5-14B wrote the edit instructions for two of them as part of the benchmark's construction.
We used Claude (Anthropic), through Claude Code, as an assistant.
For code, it carried out multi-step implementation tasks with limited step-by-step direction, including the analysis scripts that compute the reported statistics and generate the tables and figures.
For experiments and figures, the authors reviewed, edited and approved the analysis outputs and figure drafts it produced.
For writing and related work, it assisted in editing and refining the authors' text and in formatting the references.
It also helped verify the numbers in the text against the stored outputs and the references against their sources, and we gave the manuscript to Claude for reviewer-style feedback.
We did not use it to develop theoretical models, to formulate or prove mathematical claims, or for translation.
No generative AI component is part of \paef{} itself, and the MLLM judges of \cref{sec:judges} are baselines.
The authors take full responsibility for all submitted content, regardless of any LLM or AI-tool use.

%% file: sections_arxiv/appendix.tex
\input{sections_arxiv/appendix_guide}

\section{Benchmark construction and ratings}
\label{app:human_study}

\subsection{Edit instruction generation}
\label{app:instruction_gen}

\fluxk{} and \qwenedit{} receive an image-specific instruction written by InternVL3.5-14B~\citep{wang2025internvl3}, a vision-language model, so that the instruction can refer to what the image shows. It samples at temperature $0.7$ and top-$p$ $0.9$, since greedy decoding repeated a few generic wordings across images.
The prompt names the target emotion and sets four rules. \textbf{(R1)} No filter-like edits, such as fog, blur, desaturation, dimming, colour grading, vignettes or lighting-only changes. \textbf{(R2)} Specific rather than vague changes, for example ``Add a golden retriever running toward the man with a ball in its mouth'' rather than ``Add a playful element''. \textbf{(R3)} One concrete change per edit. \textbf{(R4)} Changes that refer to content in the image.
The model returns a short scene analysis, three edits with their reasons and one combined instruction, and only the combined instruction goes to the editor.

\subsection{HIT interface}
\label{app:hit}

Each HIT shows ten pairs in turn, each with the original and edited images side by side, the target emotion, the question (\emph{``How well did this edit make the image feel more [emotion] while keeping the same scene? Best edit = strong emotional shift + scene looks the same.''}), and a $0$--$4$ BARS-style rating scale with these anchors, quoted as the raters saw them (\cref{fig:hit_ui}):
\begin{itemize}[itemsep=0.1em,topsep=0.2em]
    \item $0$: \emph{Failed}: emotion didn't change, OR completely different scene
    \item $1$: \emph{Barely changed}: might be slightly more [emotion], but hard to tell
    \item $2$: \emph{Emotion shifted, messy edit}: clearly more [emotion], but random objects / distortions / senseless changes
    \item $3$: \emph{Good edit, some changes}: clearly more [emotion], same place, changes make sense for the emotion
    \item $4$: \emph{Excellent, seamless}: strongly [emotion], scene almost identical, only mood/lighting/atmosphere/minor details
\end{itemize}
The top anchor describes the seamless edit of \cref{sec:benchmark}, the strongest emotional change with the least change to the scene. It covers mood, lighting, atmosphere and minor details, including a small added or removed detail, so an edit that adds or removes a prominent object fits $3$ at best (\emph{same place, changes make sense for the emotion}).
Rule R1 (\cref{app:instruction_gen}) applies only to \fluxk{} and \qwenedit{}, the two editors that receive generated instructions, and steers them toward content changes. Their edits still receive a $4$ in $16\%$ of ratings, against $3.5\%$ for \aifword{}, which applies filters only. The other three editors receive only the target emotion.
Filter-only edits come almost only from \aifword{}, the weakest editor, so the benchmark cannot say how raters judge a strong filter-only edit.

\paragraph{Merging the top two levels.}
\label{app:capped}
To test whether the top anchor drives any conclusion, we also scored every pair with each $4$ counted as a $3$ (fixed in advance).
This changes the score of $43.7\%$ of the pairs but barely changes the results (\cref{tab:waves_full}).
\paef{} agrees with raters at $0.218$ instead of $0.219$, and at $0.224$ instead of $0.229$ on the held-out wave. The order of all $38$ scored metrics, judges and evaluators ($34$ of them in \cref{tab:waves_full}) barely moves (Kendall's $\tau_b{=}0.977$ between the two orders), \paef{} stays above every audited metric in at least $98\%$ of resamples, and its top fifth holds $2.5\%$ rated failures instead of $2.1\%$.
People's ranking of the editors, and every metric's rank correlation with it, are unchanged.
One comparison changes. HPSv3's lead over \paef{} becomes significant, in $97.5\%$ of resamples instead of $94.8\%$.
Within \fluxk{} and \qwenedit{}, EditReward still ranks edits better than \paef{} on the merged scale ($0.173$ against $0.103$, and $0.176$ against $0.086$).

The HIT HTML and the consent text will be released with the data.

\figHITUI

\subsection{Worker qualification and quality filters}

Workers were required to have $\geq 99\%$ HIT approval rate, $\geq 5{,}000$ prior approved HITs, and to be located in the US, Canada, UK, Australia, or New Zealand.
A pre-task comprehension quiz with visual examples filtered out workers who could not distinguish identity edits, content swaps, and successful emotional shifts; $6\%$ of attempted workers failed and were excluded.
Within-task quality filters excluded workers who failed $>1$ attention check, had a median response time per rating below $1.5$s or above $120$s, or gave the same rating on more than $80\%$ of their HITs (straight-lining).

\subsection{Rating provenance}
\label{app:provenance}
A mapping error in the first export of the held-out wave affected $593$ ratings on $261$ pairs. We restored them to the scores the workers submitted. Every number in the paper uses the restored ratings, and the released ratings will flag each one.
The held-out wave's ratings carry $196$ distinct worker identifiers. For the first wave we kept each rating's position within its pair but not the worker's identifier, which is all the reliability statistics below need.

\subsection{Why one joint rating}
Raters answered one question with both images side by side, and the $0$--$4$ anchors encode both of its requirements, a stronger target emotion and the same scene.
A composite metric is validated against this joint judgment, which separate emotion and preservation ratings alone would not give. Collecting both kinds on a subset would show how raters combine the two, which we leave to future work (\cref{sec:limitations}).
Raters did apply the preservation requirement. The $62$ content swaps pair an original with a genuine edit of a different image toward the same target, and none of them averaged $3$ or more (mean $0.95$, \cref{app:probes}).

\subsection{Inter-rater reliability}
We report the two-way absolute-agreement ICC~\citep{shrout1979intraclass} on the preprocessing of \cref{app:datasheet}.
Over all $1{,}406$ pairs, ICC$(2,1){=}0.483$ and ICC$(2,5){=}0.824$. ICC$(2,5)$ is $0.880$ on the first wave ($462$ pairs), $0.785$ on the held-out wave ($944$) and $0.809$ to $0.837$ across content categories.
Different workers rated different pairs, but the one-way ICC$(1,1)$ and ICC$(1,5)$ equal the two-way values to three decimals, overall and on each wave.
Krippendorff's $\alpha$ (interval), which allows unequal numbers of ratings per pair, is $0.459$ ($0.595$ and $0.387$ by wave), in line with the single-rater ICC.
All values are computed from the individual ratings.

\paragraph{Single-rater agreement.}
\label{app:ceiling}
To put the metrics' agreement on a human scale, we left out one rating of each pair and computed $\tau_b$ between the left-out ratings and the mean of the others, over $500$ random choices.
A single rater agrees with the others' mean at $\tau_b{=}0.436$ (middle $95\%$ of choices $[0.414, 0.458]$), $0.569$ on the first wave and $0.361$ on the held-out wave.
Every metric and judge stays below a single rater. \paef{} reaches $0.219$ and the best judge, Qwen3-VL-32B, $0.339$, both against the full mean.

\section{Content swaps, identity edits and the other probes}
\label{app:probes}

Two probes test the two failures of \cref{sec:current_metrics} on stimuli outside the benchmark.
\emph{Content swaps} are $62$ pairs that show a real original next to a genuine edit, toward the same target, of a \emph{different} source image; five crowd workers rated each on the benchmark's scale (mean $0.95$, none at or above $3$), and they are not among the $1{,}406$ pairs.
\emph{Identity edits} are $200$ originals shown as their own edit.
Two further probes were registered with the content swaps. \emph{Degenerate inputs} replace the edit with a black, white, grey or noise image ($800$ items), and \emph{direction reversals} score a genuine pair against the target most opposite on the circumplex ($400$).
Neither separates addition from multiplication. Every classical metric we ran on them passes the degenerate inputs, only the scene-only metrics, which never see the target, fail the reversals, and both \paef{} and the additive $\tfrac12(E{+}C)$ pass both (\cref{tab:probes_all4}).
The identity probe was registered for that reason, before it was run, and every probe was fixed before it was scored.
For every metric we set the bar at which it accepts as many of the $1{,}406$ genuine edits as the raters did ($20.3\%$, up to ties; column ``Genuine''), and count the share of each probe it accepts at that bar.
A metric passes a probe if the upper end of the $95\%$ cluster-bootstrap interval of that share is below $20.3\%$ and it scores the probe items significantly below the genuine edits (one-sided Mann--Whitney $p{<}0.05$).
The learned evaluators take the two images separately, as on the benchmark.
\Cref{tab:main} applies the same test to the factorial configurations and to \paef{} with one part changed.

Emotion-only metrics accept content swaps and reject identity edits; scene-only metrics do the reverse, and ESMI, whose two terms both score an unchanged image zero, rejects identity edits but accepts content swaps as an emotion-only metric does (\cref{tab:probes}).
\paef{} accepts none of either: the swaps have $C{=}0.03$ on average (at most $0.25$) against $0.75$ for the genuine edits, so the gate rejects them however strongly they carry the target emotion, and identity edits have no emotion shift to gate.
EditScore passes both. VIEScore passes both as well, but only on the $16$ swaps and $134$ identity edits its parser accepts, so we do not count it; EditReward rejects the swaps and accepts no identity edit at its bar, but scores identity edits almost as high as genuine ones (AUC $0.54$), so it fails the second test; HPSv3, which scores the edit without the original, accepts $19\%$ of the swaps.
The MLLM judges were scored on the side-by-side composites of the benchmark run, labelled ``original'' and ``edited'', and are held to the same matched bar.
Seven of the eight accept $21$ to $69\%$ of the content swaps; InternVL3.5-2B, Qwen2.5-VL-7B and the EmoVIT-recipe judge also accept identity edits, and only Qwen3-VL-32B passes both probes.
Because the judges give few distinct scores, their matched bars accept $36$ to $80\%$ of the genuine edits rather than $20\%$, so the AUC is the fairer comparison. It needs no bar, and it tells the same story: seven of the eight judges separate content swaps from genuine edits with an AUC of $0.55$ to $0.72$, against $0.84$ for \paef{}, and Qwen3-VL-32B reaches $0.96$.

\paragraph{\paef{}'s gate in front of a judge.}
\label{app:judgegate}
Applying $C$ to a judge's or evaluator's score (fixed in advance), as a veto where $C{<}0.5$ or as a product, makes every one that accepted content swaps reject them, but none that accepted identity edits stops accepting them, since an unchanged copy has $C{=}1$.
It raises no judge's $\tau_b$ and lowers the strong judges' (Qwen3-VL-32B from $0.339$ to $0.261$ with the veto), about as much as breaking their ties with $C$ alone does ($0.260$).

\begin{table}[!htbp]
\centering
\caption{\textbf{All four registered probes} ($\%$ accepted at the matched bar, pass test as in \cref{app:probes}), for every metric run on all four. Degenerate inputs replace the edit with a black, white, grey or noise image ($800$ items); direction reversals score a genuine pair against the target most opposite on the circumplex ($400$). The additive form accepts no identity edit but ranks identity edits above most genuine edits, so it fails that probe.}
\label{tab:probes_all4}
\setlength{\tabcolsep}{5pt}
\small
\begin{tabular}{@{}l r r r r@{}}
\toprule
\headrow Metric & {Degenerate} & {Content swaps} & {Reversals} & {Identity edits} \\
\midrule
\input{tables_arxiv/probes_all4.tex} 
\bottomrule
\end{tabular}
\end{table}

\begin{table}[!htbp]
\centering
\caption{\textbf{Content swaps and identity edits accepted} ($\%$) at each metric's matched bar, with the share of genuine edits it accepts at the same bar. \cmark: passes the probe; \xmark: fails it. AUC: probability that a random genuine edit scores above a random probe item, which needs no bar ($0.5$: no separation). EditReward accepts no identity edit but scores them almost as high as genuine edits (AUC $0.54$), so it fails the identity probe. $^a$VIEScore parses $16$ of the $62$ swaps and $134$ of the $200$ identity edits. InternVL3.5-1B, InternVL3.5-8B and the released EmoVIT weights were not run on the probes.}
\label{tab:probes}
\setlength{\tabcolsep}{5pt}
\small
\begin{tabular}{@{}l r r r r r@{}}
\toprule
\headrow & & \multicolumn{2}{c}{Content swaps} & \multicolumn{2}{c}{Identity edits} \\
\headrow Metric & {Genuine} & {Accepted} & {AUC} & {Accepted} & {AUC} \\
\midrule
\input{tables_arxiv/probes.tex} 
\bottomrule
\end{tabular}
\end{table}

\section{PAEF and the baselines in detail}
\label{app:implementation}

\subsection{Direction signals}

\paragraph{Target-class softmax shift (ES).}
We use the EmoEdit~\citep{yang2025emoedit} affective classifier (the authors' released checkpoint), a $2$-layer MLP head ($512 \to 256 \to 8$) on top of frozen CLIP-ViT-B/32~\citep{radford2021learning} \texttt{[CLS]} embeddings, trained on the EmoSet $8$-class taxonomy~\citep{yang2023emoset}.
For pair $(I_o, I_e)$ with target Mikels emotion $c$, we run both images through the classifier and compute $\mathrm{ES}(I_o, c, I_e) = s_c(I_e) - s_c(I_o)$, where $s_c(\cdot) \in [0, 1]$ is the softmax probability of class $c$.
Emo-A uses the same classifier. Per edit, it is $1$ if the classifier's top class on the edited image is the target and $0$ otherwise, so its mean over a set of edits is the accuracy that editing papers report, and its $\tau_b$ measures whether the edits it labels as the target are rated higher by people. Its many ties are handled by $\tau_b$, and its top fifth is computed as the exact expectation under random tie-breaking.

\paragraph{V/A direction projection (DA).}
We use the valence and arousal heads released by the FindingEmo authors~\citep{mertens2024findingemo}, whose dataset annotates about $25{,}000$ in-the-wild images for valence and arousal: two linear layers ($512{\to}1$) on frozen CLIP-ViT-B/32 image features. We did not train or tune them.
As an alternative we fit our own Ridge probe on the OASIS~\citep{kurdi2017oasis} images outside the benchmark, with the same features; as a direction signal it agrees less with human judgment on AffectEdit ($\tau_b{=}{+}0.150$ against $+0.183$ for the FindingEmo heads), plausibly because OASIS's lab-controlled images are less diverse than FindingEmo's.

The Mikels target $c$ is mapped to a V/A coordinate $\boldsymbol{d}^*_c$ via the NRC-VAD lexicon~\citep{mohammad2025nrc}, and DA projects onto the unit direction $(u_v, u_a) = \boldsymbol{d}^*_c / \|\boldsymbol{d}^*_c\|$.
The full mapping is given in \cref{tab:nrc_vad}.

\begin{table}[!htbp]
\centering
\caption{\textbf{NRC-VAD coordinates and unit-direction vectors} for the $8$ Mikels target emotions.
$\boldsymbol{d}^*_c$ is the stored V/A coordinate and $(u_v,u_a)$ the unit direction DA projects onto. Our implementation uses these values.}
\label{tab:nrc_vad}
\setlength{\tabcolsep}{8pt}
\begin{tabular}{@{}l S[table-format=+1.3] S[table-format=+1.3] S[table-format=+1.2] S[table-format=+1.2]@{}}
\toprule
\headrow Emotion & {$d^*_v$} & {$d^*_a$} & {$u_v$} & {$u_a$} \\
\midrule
amusement   & +0.858 & +0.674 & +0.79 & +0.62 \\
awe         & -0.062 & +0.480 & -0.13 & +0.99 \\
contentment & +0.750 & +0.220 & +0.96 & +0.28 \\
excitement  & +0.792 & +0.368 & +0.91 & +0.42 \\
anger       & -0.666 & +0.730 & -0.67 & +0.74 \\
disgust     & -0.896 & +0.550 & -0.85 & +0.52 \\
fear        & -0.854 & +0.680 & -0.78 & +0.62 \\
sadness     & -0.896 & -0.424 & -0.90 & -0.43 \\
\end{tabular}
\end{table}

\paragraph{Why a shift rather than distance to the target.}
\label{app:displacement}
An affective edit is a movement, not a destination, and the two are scored differently.
Measuring how close the edited image lands to the target's V/A coordinate, as EmotiCrafter does for generated images~\citep{dang2025emoticrafter}, rewards pairs that began near the target and penalizes pairs that began far from it, however well or badly the edit itself performed.
Displacement along the intended axis does not have that dependence on the starting point, and it is what a directional instruction actually asks for.
Projecting the observed V/A shift onto the target's unit direction measures exactly that. The projection is zero when nothing moved and positive when the movement is toward the target, and DA clips it at zero, so a shift away from the target scores zero rather than below zero.

\paragraph{DINOv2 coherence ($C$).}
$C(I_o, I_e)$ is the cosine between the L2-normalised \texttt{[CLS]} embeddings of DINOv2 ViT-B/14~\citep{oquab2023dinov2} for the original and the edit, each resized on its shorter side and centre-cropped to $224{\times}224$. It is positive on all but $2$ of the $1{,}406$ pairs.
The stored scores used a shorter side of $256$ on the first wave and $224$ on the second. Recomputing every pair with $224$ gives \paef{} a $\tau_b$ of $0.2190$ instead of $0.2185$ ($0.214$ and $0.229$ by wave), and with $256$ it gives $0.2208$ ($0.213$ and $0.232$). Our code defaults to $224$, and its per-wave setting ($256$ on the first wave, $224$ on the second) reproduces the stored scores exactly.

\paragraph{ESMI and its multiplicative variant.}
ESMI~\citep{lin2025make} scores an edit as $\tfrac12(S_\text{emo}{+}S_\text{str})$, computed with its official code and its emotion predictor, a ResNet-18 that serves both terms. $S_\text{emo}{=}\max(0,\, \mathrm{KL}_o {-} \mathrm{KL}_e)/\mathrm{KL}_o$ compares the KL divergence from the one-hot target to the predictor's softmax before and after the edit, and $S_\text{str}{=}L_\text{emo}/L_\text{full}$ is the share of the edit's mean absolute pixel change that falls inside the regions the predictor attends to on the source (Grad-CAM${>}0.5$), so it scores an unchanged image $0$ and a content swap about as high as a genuine edit.
The multiplicative variant in \cref{tab:main} keeps both terms and replaces the average by the product $S_\text{emo}{\cdot}S_\text{str}$.

\paragraph{Pixel-level preservation metrics.}
SSIM~\citep{wang2004image}, PSNR and LPIPS~\citep{zhang2018unreasonable} compare the original and the edit after both are resized to $512{\times}512$ (bicubic): SSIM with a Gaussian window ($\sigma{=}1.5$) averaged over the RGB channels, PSNR over RGB, and LPIPS with its AlexNet variant (v0.1).
We negate LPIPS so that, like the other similarities, a higher score means the edit keeps more of the original.

\subsection{Computational cost}

\paef{} runs one CLIP ViT-B/32 and one DINOv2-B/14 forward pass on each of the two images, about $238$M parameters in all.
On one NVIDIA A100-80GB it takes $59$\,ms per pair at batch size $1$ with image loading, the setting of \cref{tab:judges}, and $31$\,ms per pair batched ($32$ pairs, $6.1$\,ms of GPU forward time), so the whole benchmark needs under a minute.
On the same GPU and pairs, the zero-shot MLLM judges take $1.3$ to $3.6$\,s per pair (the affect-tuned judge $1.2$\,s) and the learned evaluators $0.3$ to $5.8$\,s, and the judges' sampled decoding makes repeated runs differ.

\section{What a composite metric needs}
\label{app:operators}

Each analysis in this section was fixed in advance unless it is marked post hoc.

\begin{table*}[t]
\centering
\caption{\textbf{The full crossing of composite parts, and \paef{} with one part changed.} The first eight rows cross the emotion term ($S_\text{emo}$ or ES), the scene term ($S_\text{str}$ or $C$) and the operator ($+$: average, $\times$: product); the first is ESMI as published. The bottom rows change one part of \paef{}. $\tau_b$ with the human mean by wave (grey: $95\%$ interval includes zero); Win: share of resamples with \paef{} higher on all pairs; Fail.: \% failures in the top fifth; Swaps, Identity: \% of $62$ content swaps and $200$ identity edits accepted at the matched bar; \cmark/\xmark: passes or fails the probe test (\cref{app:probes}); $^a$none accepted, but identity edits score above most genuine edits; $^\dagger$found after the held-out wave was examined.}
\label{tab:main}
\setlength{\tabcolsep}{3.2pt}
\footnotesize
\begin{tabular}{@{}l r r r c r r r@{}}
\toprule
\headrow Config & {First} & {Held-out} & {All} & {Win} & {Fail.} & {Swaps} & {Identity} \\
\midrule
\input{tables_arxiv/factorial.tex} 
\bottomrule
\end{tabular}
\end{table*}

\paragraph{The factorial of \cref{tab:main}, one contrast at a time.}
\Cref{tab:contrasts} gives each single change with the other two parts fixed, by wave, as paired differences on the same resamples.
Its last rows compare DA's projection with the magnitude $\|(\Delta v, \Delta a)\|$ of the predicted shift, which ignores the target direction ($\mathrm{DA}{\cdot}C$ $0.204$ against $0.174$), and DA's clip at zero with the unclipped projection. They also compare \paef{} with $\max(E,0){\cdot}C$, which never falls as $C$ rises, and ES with $\mathrm{ES}'$, the target-class softmax shift of ESMI's ResNet-18 emotion predictor.
On the full benchmark, $\mathrm{DA}{\cdot}C$ ranks the five editors in people's order (\cref{tab:editor_ranking}), every configuration with a classifier trained on EmoSet ranks \emoeditM{} first, and a classifier of no EmoSet lineage does not (\cref{tab:zeroshot}).

\begin{table}[!htbp]
\centering
\caption{\textbf{Single changes of \cref{tab:main}}, each with the other two parts fixed: paired difference in $\tau_b$ (first minus second) with its $95\%$ interval on the global draw. Grey: interval includes zero. Bounds printed as $0.000$ exclude zero before rounding.}
\label{tab:contrasts}
\setlength{\tabcolsep}{3pt}
\scriptsize
\begin{tabular}{@{}l r r r@{}}
\toprule
\headrow Change & {Wave 1 ($462$)} & {Wave 2 ($944$)} & {All ($1{,}406$)} \\
\midrule
\input{tables_arxiv/contrasts.tex} 
\bottomrule
\end{tabular}
\end{table}

\paragraph{Operator sweep.}
With the emotion signal $E{=}\tfrac12(\mathrm{DA}{+}\mathrm{ES})$ and the gate $C$ fixed, we compared ten parameter-free ways of combining them under five ways of putting the two signals on a common range (\cref{tab:operators_app}): the native scale (S0), per-axis min--max to $[0,1]$ (S1), per-axis rank-uniform transformation (S2), min--max after winsorising at the $1$st and $99$th percentiles (S3), and clamping to $[0,1]$ without a shift (S4, added after the other four).
The \L{}ukasiewicz, Einstein and Hamacher t-norms need inputs in $[0,1]$ and are undefined on the native scale.
Each operator is compared with the product on identical resamples, with Holm's correction~\citep{holm1979simple} over the nine comparisons within each scaling (six on the native scale, where three t-norms are undefined).
The sweep supports one conclusion under every scaling: addition is among the three lowest-ranked operators.
It does not single out the product. The product ties the geometric mean on the native scale, which ranks every pair with $E{\geq}0$ identically; after min--max rescaling (S1, S3) the minimum, harmonic mean and Hamacher product score significantly higher than the product, and after rank-uniform rescaling (S2) no operator scores significantly higher than it.
The rescalings that favour them are exactly those that remove the property we choose the product for: on the native scale $E{=}0$ means no emotional change and $C$ near $0$ means a different scene, so a product of the two is zero whenever either requirement fails, without assuming the two signals share a scale.

\begin{table}[!htbp]
\centering
\caption{\textbf{Operator sweep} (Kendall $\tau_b$ against the human mean, all $1{,}406$ pairs). Bold: differs from the product at Holm-adjusted $p{<}0.05$ within that scaling. S4 was added after S0--S3.}
\label{tab:operators_app}
\setlength{\tabcolsep}{4pt}
\small
\begin{tabular}{@{}l r r r r r@{}}
\toprule
\headrow Operator on $(E, C)$ & {S0 native} & {S1 min--max} & {S2 rank} & {S3 robust} & {S4 clamp} \\
\midrule
\input{tables_arxiv/operators.tex} 
\bottomrule
\end{tabular}
\end{table}

\paragraph{Weighting the two emotion signals.}
We swept $((1{-}\alpha)\,\mathrm{ES}+\alpha\,\mathrm{DA})\cdot C$, chose $\alpha$ on the first wave and tested it on the held-out wave (\cref{tab:weight_sweep}).
Every weight from $\alpha{=}0.3$ to $0.9$ agrees with raters better than either signal alone, agreement stays within $0.01$ of the best from $\alpha{=}0.6$ to $0.95$, and every weight rejects both probes.
The first-wave choice, $\alpha{=}0.8$, agrees better than \paef{} on the held-out wave ($+0.018$, $95\%$ interval $[0.003, 0.033]$) and ranks \emoeditM{} first less often, but its top fifth holds $3.2\%$ failures against $2.1\%$.
ES varies about six times as much as DA, and scaling both to unit standard deviation, which needs no ratings, gives $\alpha{=}0.85$ and the same agreement.
\paef{} keeps the equal weights it was fixed with before the held-out wave, and we report the sweep as a variant.

\begin{table}[!htbp]
\centering
\caption{\textbf{Weighting ES against DA}, $((1{-}\alpha)\,\mathrm{ES}+\alpha\,\mathrm{DA})\cdot C$. Kendall $\tau_b$ against the human mean by wave; Fail.: \% of failures in the top fifth; \emoeditM{} 1st: \% of resamples in which \emoeditM{} has the highest mean score. $\alpha$ was chosen on the first wave ($0.8$); the last row scales both signals to unit standard deviation on the first wave.}
\label{tab:weight_sweep}
\setlength{\tabcolsep}{4pt}
\small
\begin{tabular}{@{}l r r r r r@{}}
\toprule
\headrow $\alpha$ & {First} & {Held-out} & {All} & {Fail.} & {\emoeditM{} 1st} \\
\midrule
\input{tables_arxiv/weight_sweep.tex} 
\bottomrule
\end{tabular}
\end{table}

\paragraph{Gate strength.}
Weakening or strengthening the gate as $E\cdot\operatorname{sign}(C)\,|C|^{\gamma}$ ($\gamma$ from $0$ to $2$ in steps of $0.25$) shows that it does not over-penalise the scene change an affective edit needs. $\tau_b$ rises from $0.207$ at $\gamma{=}0$ to $0.219$ at $\gamma{=}1$ and flattens at $0.220$ to $0.221$ beyond it, and no stronger gate beats $\gamma{=}1$ significantly. A gate that over-penalised would peak below $\gamma{=}1$. At $\gamma{=}0$ the score differs from $E$ alone ($0.203$, \cref{tab:operators_app}) only on the $2$ pairs with $C{<}0$, whose sign the gate flips.

\paragraph{Other gates.}
\label{app:gates}
With the emotion term fixed, we replaced the DINOv2 gate by other similarities between original and edit. In \paef{}, CLIP-I gives $0.207$, $1{-}$LPIPS $0.200$ and SSIM $0.180$, against $0.219$ for $C$ (\paef{} higher in at least $99\%$ of resamples), with $4.3\%$, $5.0\%$ and $5.0\%$ failures in the top fifth against $2.1\%$, and with ES alone as the emotion term the order is the same. Of the gates scored on the probes, only $C$ rejects the content swaps. With CLIP-I, \paef{} accepts $17.7\%$ of them (AUC $0.52$ against $0.84$). The SSIM- and LPIPS-gated variants were not scored on the probe items.

\paragraph{ES with a classifier of no EmoSet lineage.}
The EmoEdit classifier behind ES, and ESMI's ResNet-18, are both trained on EmoSet, and the first also selected \emoeditM{}'s training pairs.
We computed ES with zero-shot CLIP ViT-B/32, DA's own backbone, as the shift in the softmax probability of the target among the eight Mikels emotions, with three prompt templates per emotion fixed in advance.
\Cref{tab:zeroshot} shows that the gated average with this shift agrees with raters better than \paef{} ($0.253$ against $0.219$, difference $+0.035$, $95\%$ interval $[0.006, 0.064]$; $0.267$ on the held-out wave, $0.270$ outside \emoeditM{}'s edits and sources), ranks the editors as people do, never putting \emoeditM{} first across resamples, and rejects both probes. Its top fifth, however, holds $5.0\%$ failures against \paef{}'s $2.1\%$.
By the decision rule fixed with the test, we report it as a classifier-independent variant of \paef{}, added after the held-out wave had been examined and therefore not part of the frozen design.
Given the same classifier in both of its terms, ESMI improves from $0.086$ to $0.168$ and also ranks the editors as people do, but stays below the gated average ($0.253$, higher in every resample, on both waves) and accepts $40\%$ of the content swaps. With the classifier held fixed, the difference lies in the composition.
The same holds for each classifier we scored, a comparison fixed in advance for the EmoEdit classifier and zero-shot CLIP and post hoc for ESMI's ResNet-18. With the classifier shared, \paef{}'s composition beats ESMI's better operator by $+0.079$ $[0.051, 0.108]$ with the ResNet-18, $+0.066$ $[0.036, 0.094]$ with the EmoEdit classifier and $+0.085$ $[0.060, 0.112]$ with zero-shot CLIP, on both waves, and only it rejects the content swaps, of which ESMI accepts $21$ to $40\%$.

\begin{table}[!htbp]
\centering
\caption{\textbf{ES from zero-shot CLIP} ($\mathrm{ES}_\text{zs}$, no EmoSet lineage) against \paef{} and its references. $\tau_b$ on the held-out wave, all pairs and the $662$ pairs outside \emoeditM{}'s edits and sources (grey: $95\%$ interval includes zero); within-editor mean; Fail.: \% failures in the top fifth; $\rho$: rank correlation of per-editor means with people's across resamples (median, $95\%$ interval); EmoEdit 1st: \% of resamples ranking \emoeditM{} first; probes as in \cref{tab:main}.}
\label{tab:zeroshot}
\setlength{\tabcolsep}{2.2pt}
\scriptsize
\begin{tabular}{@{}l r r r r r l r r r@{}}
\toprule
\headrow Config & {Held-out} & {All} & {Outside EmoEdit} & {Within-ed.} & {Fail.} & {$\rho$} & {EmoEdit 1st} & {Swaps} & {Identity} \\
\midrule
\input{tables_arxiv/zeroshot_es.tex} 
\bottomrule
\end{tabular}
\end{table}

\paragraph{Combining DA and ES.}
\label{app:within_e}
After the design was frozen, we also combined the two signals inside $E$ by their maximum, minimum, product and geometric mean, each multiplied by $C$ (post hoc). On the first wave the choice makes no difference. On the held-out wave the minimum, product and geometric mean lose agreement, and the maximum scores significantly higher than the average ($0.239$ against $0.229$, in $98.8\%$ of resamples, and $0.225$ against $0.219$ in $95.1\%$ on all pairs). \paef{} keeps the average, which was fixed before the held-out wave was examined.

\section{How far \paef{} goes}
\label{app:reach}

\FloatBarrier
\subsection{By collection wave}

\Cref{tab:waves_full} extends \cref{tab:main} to every metric, judge and evaluator, as rated and with every $4$ counted as a $3$ (\cref{app:capped}).
\label{app:noaif}
\aifword{}'s $100$ pairs exist only in the held-out wave, so we also compared the waves on the four editors they share (fixed in advance). There \paef{} reaches $0.178$ $[0.133, 0.221]$ on the held-out wave against $0.213$ $[0.150, 0.274]$ on the first, and the judges fall as far or further (Qwen3-VL-32B from $0.371$ to $0.286$, InternVL3.5-14B from $0.364$ to $0.286$, EditReward from $0.301$ to $0.232$), in line with the lower agreement among the held-out wave's raters (\cref{app:ceiling}). On those pairs \paef{} scores above every audited metric, significantly above all but Emo-A ($0.144$, \paef{} higher in $90\%$ of resamples), and the zero-shot variant reaches $0.224$.
\paef{} scores above every audited metric on each wave, and on the held-out wave it is higher than each of them in at least $96\%$ of resamples. Most metrics score similarly on both waves. The exceptions, whose $\tau_b$ moves by more than $0.05$ between the waves, are OASIS-DA, SSIM and $-$LPIPS, which gain about $0.06$ on the second, and InternVL3.5-1B and the EmoVIT-recipe judge, which lose $0.08$ and $0.11$.

\begin{table}[!htbp]
\centering
\caption{\textbf{Metrics, judges and evaluators by collection wave}, as rated and with every $4$ counted as a $3$ (merged, \cref{app:capped}). Kendall $\tau_b$ against the human mean. $P$: share of resamples in which \paef{} scores higher on all pairs. Grey: $95\%$ interval includes zero. The matched-runner Qwen2.5-VL-7B is the control for the EmoVIT-recipe judge (\cref{app:vlm_judge}).}
\label{tab:waves_full}
\setlength{\tabcolsep}{4pt}
\small
\begin{tabular}{@{}l r r r c r r c@{}}
\toprule
\headrow & \multicolumn{4}{c}{As rated} & \multicolumn{3}{c}{Merged} \\
\cmidrule(lr){2-5}\cmidrule(l){6-8}
\headrow Metric & {Wave 1 ($462$)} & {Wave 2 ($944$)} & {All ($1{,}406$)} & {$P$} & {Wave 2} & {All} & {$P$} \\
\midrule
\input{tables_arxiv/waves_capped.tex} 
\bottomrule
\end{tabular}
\end{table}

\FloatBarrier
\subsection{Editors, image sources and target emotions}
\label{app:per_emotion}

\paef{} is positive on all $16$ slices of $5$ editors, $3$ image sources and $8$ target emotions, with a $95\%$ interval above zero on $15$ (\cref{tab:robustness_app}, and every slice value will be in the release).
Emo-S, Emo-A, FindingEmo-DA, \paef{}'s two single-signal variants, the additive $(\mathrm{ES}, C)$ ablation, Qwen3-VL-32B and the matched-runner Qwen2.5-VL-7B are also positive on all $16$, and so are ESMI and its emotion term, whose intervals clear zero on only $5$ and $8$. The scene-only metrics are negative on $5$ to $14$, and SSIM, PSNR and LPIPS are not in \cref{tab:robustness_app}.
\paef{}'s worst slice ($+0.08$, \fluxk{}) is the highest of any metric, and within noise of the worst slices of the other metrics that stay positive, except ESMI's (\cref{tab:robustness_app}).
Eight of the nine judges are negative on \aifword{} edits, where \paef{} and every emotion-only metric but CLIPScore ($-0.025$) stay positive (\cref{tab:within_editor_all}). These edits are not small (\cref{app:datasheet}), so edit size does not explain why the judges fail on them.

\begin{table}[!htbp]
\centering
\caption{\textbf{Every metric on the $16$ fixed slices} ($5$ editors, $3$ image sources, $8$ target emotions).
Negative: slices with $\tau_b{<}0$. CI${>}0$: slices whose $95\%$ interval lies above zero.
Worst: the lowest slice $\tau_b$ with the interval of the minimum over slices.
$P$: share of resamples in which \paef{}'s worst slice is higher than the metric's.
\paef{}'s worst slice is the highest point estimate, within noise of the other metrics that stay positive except ESMI ($P{=}0.97$).}
\label{tab:robustness_app}
\setlength{\tabcolsep}{4pt}
\small
\begin{tabular}{@{}l r r l r c@{}}
\toprule
\headrow Metric & {Negative} & {CI${>}0$} & {Worst [95\% CI]} & {Best} & {$P$} \\
\midrule
\input{tables_arxiv/slices_summary.tex} 
\bottomrule
\end{tabular}
\end{table}

\FloatBarrier
\subsection{MLLM judges and learned evaluators}
\label{app:vlm_judge}

\begin{table}[!htbp]
\centering
\caption{\textbf{MLLM judges across scale} (Kendall's $\tau_b$ against the human mean, all $1{,}406$ pairs, zero-shot, identical rubric and side-by-side composites; only the checkpoint changes).
Scale: total parameters, including the vision encoder. Re-running a judge at the sampling settings used here moves its own $\tau_b$ by ${\sim}0.025$, so we order judges against \paef{} but not against each other.
The two affect-oriented judges are discussed below.}
\label{tab:vlm_scale}
\setlength{\tabcolsep}{6pt}
\renewcommand{\arraystretch}{1.1}
\small
\begin{tabular}{@{}l r S[table-format=+1.3] r r@{}}
\toprule
\headrow Judge & Scale & {$\tau_b$} & Parsed & Distinct \\
\midrule
InternVL3.5-1B          & 1\,B    & +0.089 & 1{,}405 & 5 \\
InternVL3.5-2B          & 2\,B    & +0.058 & 1{,}406 & 7 \\
\ours \paef{} (ours)    & 0.24\,B & +0.219 & 1{,}406 & 1{,}406 \\
Qwen2.5-VL-7B           & 8\,B    & +0.200 & 1{,}406 & 5 \\
InternVL3.5-4B          & 4\,B    & +0.297 & 1{,}406 & 5 \\
InternVL3.5-8B          & 8\,B    & +0.259 & 1{,}406 & 9 \\
InternVL3.5-14B         & 14\,B   & +0.329 & 1{,}406 & 8 \\
Qwen2.5-VL-32B          & 32\,B   & +0.299 & 1{,}406 & 8 \\
InternVL3.5-38B         & 38\,B   & +0.318 & 1{,}406 & 8 \\
Qwen3-VL-32B            & 32\,B   & +0.339 & 1{,}406 & 8 \\
\midrule
\tabgroup{5}{Affect-oriented} \\
EmoVIT (released weights)            & 7\,B & +0.091 & 1{,}369 & 5 \\
EmoVIT-recipe Qwen2.5-VL-7B          & 8\,B & +0.241 & 1{,}406 & 6 \\
\bottomrule
\end{tabular}
\end{table}

\paragraph{Judges.}
We evaluate the InternVL3.5 family at $1$, $2$, $4$, $8$, $14$ and $38$B~\citep{wang2025internvl3}, Qwen2.5-VL-7B and -32B~\citep{bai2025qwen25vlreport}, and Qwen3-VL-32B~\citep{qwen3vl} as zero-shot judges (\cref{tab:vlm_scale}).
Every judge sees the original and edited image as a single side-by-side composite (each image resized to $512{\times}512$, side by side on a $1040{\times}540$ canvas under the labels ``ORIGINAL'' and ``EDITED $\to$ [emotion]'') and the same prompt, reproduced below; only the checkpoint changes.
Like the raters, a judge is given the target emotion but not the instruction the editor received. The prompt states the raters' two criteria, emotional impact and content preservation, on the same $0$--$4$ scale, with anchors condensed from theirs (\cref{app:human_study}). The two sets of anchors differ in one respect. The raters' $0$ covers a completely different scene, while the prompt puts lost content at $1$. Under this prompt, Qwen3-VL-32B still separates content swaps from genuine edits with an AUC of $0.96$ (\cref{tab:probes}).
All judges use this one prompt. The prompt variants of the affect-specialisation test below were tried on one judge only, all agreed less with the raters, and none replaced it.
\begin{quote}\small\ttfamily\raggedright
You are evaluating an emotional image edit.\\[0.4em]
You will see one image with two halves:\\
\ \ - LEFT\ \ half: the ORIGINAL image\\
\ \ - RIGHT half: the EDITED version, which was supposed to evoke the emotion: \{target\_emotion\}\\[0.4em]
Rate the quality of this emotional edit on a 0\textendash 4 scale (the same scale used in our human study):\\
\ \ 0 = no effect or wrong direction (image fails to convey \{target\_emotion\})\\
\ \ 1 = weak effect; target barely visible OR original content lost\\
\ \ 2 = moderate effect; target somewhat noticeable, content partially preserved\\
\ \ 3 = strong effect; target clearly conveyed and original content mostly preserved\\
\ \ 4 = excellent effect; target convincingly evoked with original content well preserved\\[0.4em]
You should weigh BOTH:\\
\ \ (a) Emotional impact: how strongly the edit conveys "\{target\_emotion\}"\\
\ \ (b) Content preservation: how recognizably the original scene/subject is kept\\[0.4em]
Respond with EXACTLY this JSON object on a single line, no extra text, no code fences:\\
\{"score": \textless number 0\textendash 4, may be fractional\textgreater, "reasoning": "\textless one short sentence\textgreater"\}
\end{quote}
Decoding samples at temperature $0.3$ and top-$p$ $0.9$, with each model's own image preprocessing.
A reply without a parsable score is recorded as missing, which happened once for InternVL3.5-1B and $37$ times for EmoVIT.
Every judge returns $5$ to $9$ distinct values over the $1{,}406$ pairs, so a fixed-size selection of a judge's top-scored pairs is partly filled by tie-breaking; we break ties by exact expectation wherever a top band is reported.
Following the MLLM-as-a-judge literature~\citep{chen2024mllmjudge}, we treat these judges as strong but costly baselines rather than as ground truth.
The timings in \cref{tab:judges} come from one run per model on a single A100-80GB at batch size $1$, over the same $50$ pairs after $3$ warm-ups, with image loading and without model loading. The fine-tuned judge ($0.23$\,s per pair) was timed in its own run.

\paragraph{Affect specialisation.}
\textbf{Prompting.} Adding affect elements to InternVL3.5-14B's prompt one at a time, in an order fixed in advance (an expert-annotator persona, a definition of the emotion a typical viewer would read, a two-factor valence and arousal instruction, and anchors reworded in affective terms), lowered $\tau_b$ from $+0.329$ to $+0.315$, $+0.315$, $+0.295$ and $+0.251$. Rewording the anchors caused the largest drop.
\textbf{EmoVIT.} The released EmoVIT weights~\citep{xie2024emovit}, with the same composites and rubric, greedy decoding and a looser parser, reach $+0.091$, with $1{,}369$ of $1{,}406$ replies parsed and $5$ distinct scores. EmoVIT is trained to recognise emotion in single images, and its $224{\times}224$ encoder sees each half of a composite at about $112$\,px.
\textbf{The EmoVIT recipe on a stronger backbone.} A public third-party reproduction of the recipe on Qwen2.5-VL-7B (\texttt{wudq/EmoViT-Qwen2.5-Reproduce} on the Hugging Face Hub), run through the same code as its base model, reaches $+0.241$ against $+0.214$ for the base. The gain comes from the first wave, and on the held-out wave the tuned judge scores $+0.210$, below \paef{}'s $+0.229$.
The Qwen2.5-VL-7B row of \cref{tab:vlm_scale} ($+0.200$) comes from a different runner, so the matched-runner base is the control for the recipe.

\paragraph{Fine-tuning a small judge on our ratings.}
We fine-tuned Qwen2.5-VL-7B on AffectEdit's human scores with LoRA~\citep{hu2022lora} (rank $16$, $\alpha{=}32$, attention projections, learning rate $10^{-4}$, $3$ epochs) in $5$-fold cross-validation stratified by target emotion, scoring each fold with the model trained on the other four. These folds are not grouped by source image (grouped folds below).
The prompt is the standard rubric with a one-digit reply, the training target is the rounded human mean, and the score is the expected digit under the softmax over the five digit tokens, so scoring is deterministic.
Over training sets of $0$, $100$, $200$ and all ${\sim}1{,}125$ pairs per fold, a sweep fixed in advance on folds stratified by target emotion and not grouped by source image, the mean $\tau_b$ rises from $+0.211$ to $+0.270$, $+0.291$ and $+0.332$, against \paef{}'s $+0.218$ on the same folds. The advantage over \paef{} is $+0.052$, $+0.073$ and $+0.114$, with an interval excluding zero only for the full training set.
Pooled over the held-out folds, the fully tuned judge's top fifth holds $2.5\%$ failures and $39.0\%$ successes, against \paef{}'s $2.1\%$ and $31.6\%$. The sweep took $1.9$ GPU-hours.

\paragraph{Folds grouped by source image.}
In the stratified folds, $66$ to $75\%$ of each fold's test pairs share their source image with a training pair. We reran both ends of the sweep with folds grouped by source image and nothing else changed (fixed in advance).
The tuned judge reaches $0.338\pm0.027$ over the five folds, against \paef{}'s $0.219\pm0.026$ on the same folds, and its pooled advantage is $+0.083$ $[0.046, 0.123]$. The untrained readout reaches $0.212\pm0.026$.
Shared source images therefore do not explain the tuned judge's lead.

\paragraph{General-purpose learned evaluators.}
\label{app:learned_evals}
We also scored all $1{,}406$ pairs with four learned evaluators, EditReward, EditScore and HPSv3 with their official code and pinned weights, and VIEScore with its official prompts in our own Qwen2.5-VL-7B wrapper (its repository has none), all on V100 GPUs: the editing reward models EditReward~\citep{wu2026editreward} (the mean of its two heads) and EditScore~\citep{luo2026editscore} (its official overall score, sampled at temperature $0.7$), both given an instruction built from the target alone, ``Make this image feel more [\emph{emotion}]'', never the editor's own instruction; the preference model HPSv3~\citep{ma2025hpsv3}, which scores the edited image against ``a photo that feels [\emph{emotion}]'', with the difference between its scores for the edit and the original as a secondary readout; and VIEScore~\citep{ku2024viescore} with a Qwen2.5-VL-7B backbone, given the same instruction.
The protocols, the readouts and the choice of headline variant were fixed in advance.
VIEScore's official parser rejects $197$ of its answers under the headline setting and $856$ under the other pre-specified setting (repetition penalty $1.05$), reported as a second row; those pairs are left out rather than filled in, so its $\tau_b$ covers only the pairs it parsed, on which \paef{} reaches $+0.201$ against its $+0.163$ (\paef{} higher in $94.9\%$ of resamples, just short of significance).

\Cref{tab:learned_evals} lists the results.
EditReward agrees with the raters better than \paef{} overall and on both waves, HPSv3 is ahead overall, though just short of significance, EditScore is level and VIEScore behind, and every evaluator's top fifth holds more human-rated failures than \paef{}'s.
All four evaluators order the five editors exactly as the raters do, from \qwenedit{} to \aifword{}, which accounts for part of their lead, since \paef{}'s classifier term favours \emoeditM{}'s edits (\cref{app:editor_ranking}).
Within editors, EditReward, HPSv3 and EditScore are all level with \paef{} ($0.159$, $0.124$ and $0.098$ against $0.138$), and none of the three is above zero on \aifword{} edits, where \paef{} reaches $+0.248$ (\cref{tab:within_editor_all}).

\begin{table}[!htbp]
\centering
\caption{\textbf{General-purpose learned evaluators} (Kendall $\tau_b$ against the human mean).
Seconds per pair come from the same single-A100 timing run as \cref{tab:judges}; the repetition-penalty variant of VIEScore was not timed.
$P$: share of resamples in which \paef{} scores higher; for the VIEScore rows it compares scores on different pair sets (see text).
Failures: share of human-rated failures in the top fifth, as in \cref{tab:topband_app}.}
\label{tab:learned_evals}
\setlength{\tabcolsep}{2.5pt}
\footnotesize
\begin{tabular}{@{}l l r r r r r r r r@{}}
\toprule
\headrow Evaluator & Backbone & {s/pair} & {Parsed} & {Dist.} & {Wave 1} & {Wave 2} & {All} & {$P$} & {Fail.\,\%} \\
\midrule
\input{tables_arxiv/learned_evals.tex} 
\bottomrule
\end{tabular}
\end{table}

\FloatBarrier
\subsection{Within editors, and ranking the editors}

\paragraph{Within each editor.}
\Cref{tab:within_editor_all} gives each method's agreement within each editor and its within-editor mean, weighted by the editors' pair counts, with intervals on the same resamples (fixed in advance).
Within an editor, \paef{}'s lead over the metrics in current use shrinks ($0.138$ against $0.116$ for Emo-S, $0.088$ for ESMI) and Emo-A draws level ($0.136$), while three of the zero-shot judges and the tuned judge rank edits within an editor clearly better ($0.18$ to $0.21$) and EditReward is level ($0.159$).

\begin{table}[!htbp]
\centering
\caption{\textbf{Agreement within each editor.} Pooled $\tau_b$; the within-editor mean weighted by pair counts, with its $95\%$ interval; $P$: share of resamples in which \paef{}'s within-editor mean is higher; $\tau_b$ within each editor (grey: interval includes zero). The five scene-only metrics and ESMI's structure term $S_\text{str}$, whose within-editor means range from $-0.093$ to $-0.034$, and the V/A-magnitude ablation ($+0.005$) are not shown. VIEScore, also not shown, reaches $-0.138$ on \aifword{} edits, with an interval that includes zero.}
\label{tab:within_editor_all}
\setlength{\tabcolsep}{2.2pt}
\scriptsize
\begin{tabular}{@{}l r r c r r r r r@{}}
\toprule
\headrow Method & {Pooled} & {Within-editor mean} & {$P$} & {AIF-W.} & {EmoEdit} & {EmoEd.-r} & {FLUX} & {Qwen} \\
\midrule
\input{tables_arxiv/within_editor_trim.tex} 
\bottomrule
\end{tabular}
\end{table}

\paragraph{Editor ranking.}
\label{app:editor_ranking}
Humans rank \qwenedit{} first, then \fluxk{}, \emoeditM{}, \emoeditor{} and \aifword{}; $\mathrm{DA}{\cdot}C$ reproduces this order exactly, as do the four learned evaluators of \cref{app:learned_evals}.
\paef{} ranks \emoeditM{} first, as do Emo-S, Emo-A and $\mathrm{ES}{\cdot}C$, which rest on the same classifier as ES, and FindingEmo-DA, ESMI and CLIP-I, which do not; gating the direction signal alone, $\mathrm{DA}{\cdot}C$, reproduces the human order on the full benchmark, and seven of the nine judges rank \fluxk{} first (\cref{tab:editor_ranking}).
\emoeditM{}'s training pairs were selected with that classifier~\citep{yang2025emoedit}, so a metric built on it partly scores that editor on its own selection signal, and the fire shortcut of \cref{sec:limitations} concentrates in \emoeditM{} edits as well.

\begin{table}[!htbp]
\centering
\caption{\textbf{Editor ranking.} Spearman $\rho$ between each metric's per-editor mean score and the human per-editor mean over the $5$ editors, and the editor each ranks first.
With five editors, $\rho$ moves in steps of $0.1$. Of the nine zero-shot judges, seven rank \fluxk{} first and two \qwenedit{}.}
\label{tab:editor_ranking}
\setlength{\tabcolsep}{5pt}
\small
\begin{tabular}{@{}l r l@{}}
\toprule
\headrow Metric & {$\rho$} & Ranked first \\
\midrule
\input{tables_arxiv/editor_ranking_metrics.tex} 
\bottomrule
\end{tabular}
\end{table}

\FloatBarrier
\subsection{The top fifth}

\paragraph{Top fifth.}
\Cref{tab:topband_app} lists, for $32$ metrics, judges and evaluators, the share of human-rated successes and failures among its $282$ top-scored pairs, one fifth of the benchmark, with ties at the cut broken by exact expectation.
Adding ES to DA leaves $\tau_b$ within noise but cuts the failures in the top fifth from $5.3\%$ to $2.1\%$; \paef{}'s top fifth contains fewer failures than that of every baseline and zero-shot judge in at least $95\%$ of resamples (than the learned evaluators' in at least $92\%$), and fewer successes than the best judges'.

\begin{table}[!htbp]
\centering
\caption{\textbf{Top fifth of each metric} ($282$ of $1{,}406$ pairs; for VIEScore and EmoVIT a fifth of their parsed pairs). Successes: $\bar h{\geq}3$ (base rate $20.3\%$). Failures: $\bar h{\leq}1$. $P$: share of resamples in which \paef{}'s failure rate is lower.}
\label{tab:topband_app}
\setlength{\tabcolsep}{4pt}
\small
\begin{tabular}{@{}l l l c@{}}
\toprule
\headrow Metric & Successes \% [95\% CI] & Failures \% [95\% CI] & $P$ \\
\midrule
\input{tables_arxiv/topband.tex} 
\bottomrule
\end{tabular}
\end{table}

\paragraph{What each metric's top fifth holds.}
\label{app:topfifth}
Counted against the human ratings, the top fifth holds $34$ failures for ESMI, $72$ for CLIP-I and $6$ for \paef{}. Labelled with \paef{}'s own signals, the failures of emotion-only metrics replace the scene ($C{<}0.5$) more often than failures overall do ($26$ to $64\%$ against $21.6\%$), and those of scene-only metrics leave the emotion unchanged ($|E|{<}0.02$, $51$ to $58\%$).

\section{Where \paef{} is weak: cue audit, subsets and failure cases}
\label{app:robustness}

\paef{} is built from frozen backbones, so it can inherit their shortcuts, for instance a learned association between warm colours and joy.
We measured such inheritance against the human ratings rather than against constructed stimuli alone.

\paragraph{Method.}
For each pair we take the rank residual, \paef{}'s percentile minus the human percentile, and regress it on a standardised cue: colour warmth, luminance, saturation and contrast measured on the pixels, and the presence of added fire, balloons or celebration objects measured by CLIP ViT-L/14 detectors, a different backbone from ES's ViT-B/32.
A cue that humans weight as heavily as \paef{} does cancels to a zero slope, so only \emph{excess} reliance registers; slopes are in percentile points per standard deviation of the cue, with cluster-bootstrap intervals.
We tested $11$ cue--target cells chosen in advance (\cref{tab:bias_app}), so a cell survives Bonferroni correction at $p{<}0.05/11$.

\paragraph{Findings.}
The warm-colour shortcut is not detected. For positive targets the warmth slope is $-0.74$, with an interval spanning zero.
Darkening and desaturation move the classifier toward fear and sadness, but \paef{} does not weight them above the raters.
One cell survives the correction. \paef{} over-rewards added fire when the target is anger or fear.
The excess comes from ES and not from DA (\cref{tab:bias_components_app}). The EmoSet-trained classifier rewards added fire toward anger, while the V/A probe does not, and averaging the two dilutes the prior.
It concentrates in \emoeditM{} edits (slope $+12.99$, $95\%$ CI $[+3.54, +20.97]$), the editor whose training pairs were selected with the same classifier.
It carries part, not all, of the anger result: removing the fire pairs, or regressing the fire cue out of both scores, lowers \paef{}'s $\tau_b$ on anger from $+0.275$ to between $+0.140$ and $+0.249$ depending on the rule, still clearly positive.
Balloons toward amusement give a positive slope ($+5.76$, $p{=}0.037$) that does not survive the correction, and on the $39$ pairs that add balloons \paef{} carries no signal (\cref{tab:subsets_app}).
Pooled over all $1{,}406$ pairs with each target emotion as its own baseline, no cue shows excess reliance above one percentile point (slopes $-0.88$ to $+0.84$, every interval spanning zero).

\begin{table}[!htbp]
\centering
\caption{\textbf{Excess reliance on visual cues}: slope of \paef{}'s rank residual on each cue, in percentile points per standard deviation. Positive means \paef{} rewards the cue more than raters do. For the dark rows the cue is the change in luminance, so there a negative slope means \paef{} rewards darkening more than raters do. The rows that combine several targets centre residual and cue within each target emotion. Only fire $\to$ anger+fear survives Bonferroni correction over the $11$ cue--target cells ($p{<}0.05/11$).}
\label{tab:bias_app}
\setlength{\tabcolsep}{4pt}
\small
\begin{tabular}{@{}l r r l r@{}}
\toprule
\headrow Cue $\to$ target & $n$ & Slope & 95\% CI & $p$ \\
\midrule
\input{tables_arxiv/bias_residuals_cells.tex} 
\bottomrule
\end{tabular}
\end{table}

\begin{table}[!htbp]
\centering
\caption{\textbf{Which signal carries the excess.} The same residual slope computed with ES alone, DA alone, and \paef{}, for one row of each cue in \cref{tab:bias_app}, and for fire $\to$ anger+fear, the one cell that survives Bonferroni correction. For dark $\to$ sad+fear the cue is the change in luminance, as there. $^\ddagger$Computed after the rest of the table, with the same code and a protocol fixed in advance.}
\label{tab:bias_components_app}
\setlength{\tabcolsep}{4pt}
\small
\begin{tabular}{@{}l r l l r@{}}
\toprule
\headrow Cue $\to$ target & $n$ & ES only [95\% CI] & DA only [95\% CI] & \paef{} \\
\midrule
\input{tables_arxiv/bias_components.tex} 
\bottomrule
\end{tabular}
\end{table}

\paragraph{Subtle edits, faces and conflicting cues.}
\Cref{tab:subsets_app} scores \paef{} on subsets of real benchmark pairs, with the human ratings as the arbiter. The subsets were fixed in advance, and those added afterwards are marked exploratory.
\textbf{Edit size.} Splitting pairs into thirds by mean pixel change, agreement is lowest on the largest edits, not the smallest.
\textbf{Faces.} A CLIP ViT-L/14 probe trained on $160$ hand-labelled source images ($92.5\%$ cross-validated accuracy; an OpenCV Haar detector reached $71\%$ and was discarded) flags $330$ pairs whose source contains a legible face; \paef{}'s agreement there does not differ detectably from the rest (difference $-0.015$, $95\%$ CI $[-0.099, +0.070]$). The probe detects that a face is present, not that the edit changed its expression, so expression-level sensitivity remains untested.
\textbf{Conflicting cues.} A metric that tracked only ``warmer and brighter'' would fail where the colour change points against the instruction, such as a darker, greyer image for \emph{amusement}. On the $428$ pairs where it does, \paef{}'s agreement does not drop. Its weakest colour-cue subset is the opposite one, a strong colour change that agrees with the target, where it partly follows the cue, as Emo-S and FindingEmo-DA do while InternVL3.5-14B does not. Among the $12$ subset contrasts, an exploratory family separate from the cue audit of \cref{tab:bias_app}, only the strong-conflict versus strong-agreement contrast survives Bonferroni correction, and the conflict advantage is carried by the EmoEdit source images, so we claim only that conflicting cues do not break \paef{}.
\textbf{Balloons.} On $39$ pairs that add balloons, mostly for amusement, \paef{} carries no signal while InternVL3.5-14B does; Emo-S and FindingEmo-DA fail there too.
\textbf{Styling alone.} On $2{,}000$ constructed stimuli that change only colour styling ($250$ source images, a ``happy'' or ``sad'' look, scored toward each of the four targets that share the look's valence), \paef{} averages $17\%$ of the score of a genuine edit, $29\%$ in its worst cell (a sad look on positive content), and $1.3\%$ of the stimuli reach the top fifth of real edits.

\begin{table}[!htbp]
\centering
\caption{\textbf{\paef{} on subsets of AffectEdit} (Kendall $\tau_b$ against the human mean, cluster-bootstrap $95\%$ intervals over source images, from this analysis's own draw, which gives $[0.186, 0.253]$ for all pairs where the global draw gives $[0.184, 0.252]$). Protocol: fixed in advance. Exploratory: added afterwards. The Person rows use the zero-shot content labeller named in the protocol, and \cref{tab:categories_app} gives the validated labeller's values. Face rows use four face definitions: the ViT-L/14 face probe used in the text, hand labels where available and the probe elsewhere, zero-shot CLIP, and the OpenCV detector, which reached $71\%$ accuracy and is not used in the text.}
\label{tab:subsets_app}
\setlength{\tabcolsep}{4pt}
\small
\begin{tabular}{@{}l l r r l@{}}
\toprule
\headrow Subset & Family & $n$ & $\tau_b$ & 95\% CI \\
\midrule
\input{tables_arxiv/e8_subsets.tex} 
\bottomrule
\end{tabular}
\end{table}

\paragraph{Content categories.}
A ViT-L/14 probe trained on the $843$ OASIS images outside the benchmark, using OASIS's human category labels, labels the source images; on the $57$ OASIS images inside the benchmark it is $93.0\%$ accurate ($95\%$ CI $[83.3, 97.2]$).
Scenes account for $38.9\%$ of pairs, people $28.3\%$, objects $18.8\%$ and animals $14.0\%$.
Edit quality depends only slightly on category (Kruskal--Wallis on the human score, $H{=}10.59$, $p{=}0.014$, $\varepsilon^2{=}0.005$).
\paef{} is positive in all four categories, with every interval above zero (\cref{tab:categories_app}), and rater agreement is flat across them (ICC$(2,5)$ from $0.809$ to $0.837$).

\begin{table}[!htbp]
\centering
\caption{\textbf{By content category.} Kendall $\tau_b$ against the human mean with $95\%$ intervals; ICC$(2,5)$ of the ratings within each category.}
\label{tab:categories_app}
\setlength{\tabcolsep}{3pt}
\footnotesize
\begin{tabular}{@{}l r r l l l r@{}}
\toprule
\headrow Category & $n$ & Share & \paef{} & Emo-S & IVL-14B & ICC$(2,5)$ \\
\midrule
Scene  & 547 & 38.9\% & $+0.20$ [$+0.14$, $+0.25$] & $+0.16$ [$+0.10$, $+0.22$] & $+0.33$ [$+0.27$, $+0.39$] & 0.809 \\
Person & 398 & 28.3\% & $+0.20$ [$+0.14$, $+0.27$] & $+0.13$ [$+0.06$, $+0.19$] & $+0.31$ [$+0.24$, $+0.37$] & 0.824 \\
Object & 264 & 18.8\% & $+0.28$ [$+0.20$, $+0.36$] & $+0.24$ [$+0.16$, $+0.33$] & $+0.36$ [$+0.27$, $+0.45$] & 0.837 \\
Animal & 197 & 14.0\% & $+0.19$ [$+0.09$, $+0.29$] & $+0.15$ [$+0.06$, $+0.25$] & $+0.30$ [$+0.20$, $+0.40$] & 0.835 \\
\bottomrule
\end{tabular}
\end{table}

\subsection{Failure cases}
\label{app:appendix_failure}

\paef{}'s errors take two forms.
\textbf{False positives} ($\bar h{\leq}1$ but \paef{} in its top fifth) have large ES and high $C$. Over the six false positives in the top fifth, DA's median is $0.10$, against $0.11$ for the top fifth's $89$ true successes, so what lifts them is ES.
\textbf{False negatives} ($\bar h{\geq}3$ but \paef{} in its bottom fifth) mostly have negative ES. $22$ of the $30$ human-rated successes in \paef{}'s bottom fifth have negative ES, and their sources' median probability of the target is $0.43$, against $0.002$ over all pairs, so the classifier already saw the target in the source and reports a drop.
Both modes enter through ES.

\section{AffectEdit datasheet}
\label{app:datasheet}

We follow the datasheet for datasets format~\citep{gebru2021datasheets}.

\paragraph{Motivation.}
AffectEdit was created to enable reliability-validated evaluation of affective image editing metrics, an emerging task for which, to our knowledge, no public benchmark released per-edit ratings with reported rater agreement.

\paragraph{Composition.}
$N{=}1{,}406$ edit pairs, each consisting of (original image, edited image, target Mikels emotion).
Sources: $5$ editing models (AIF-Word, EmoEdit, EmoEditor, FLUX.1 Kontext, Qwen-Image-Edit), $3$ image sources (OASIS-80, EmoPair-504 and EmoEdit-416, named by the size of each source pool, of which $731$ images appear in the benchmark), $8$ target Mikels emotions (amusement, awe, contentment, excitement, anger, disgust, fear, sadness).
Every edited image is machine-generated; the originals are photographs from the three sources.
By a validated category probe (\cref{app:robustness}), $38.9\%$ of pairs show scenes, $28.3\%$ people, $18.8\%$ objects and $14.0\%$ animals.
The benchmark was assembled in two collection waves. Each pair has $k{\geq}4$ human ratings on a $0$--$4$ BARS-style scale, $k{=}5$ for $1{,}271$ of the $1{,}406$ pairs (median $5$, range $4$--$10$); $7{,}144$ total individual ratings.

\paragraph{Collection.}
Edits were generated using each editing model's standard inference pipeline with default hyperparameters.
Human ratings were collected via Amazon Mechanical Turk in two waves (\cref{sec:exp_setup}). The workers, their qualification and pay are described in \cref{app:human_study,app:ethics}, and $593$ held-out-wave ratings were restored after an export error (\cref{app:provenance}).

\paragraph{Preprocessing.}
A pair's human score is the mean of all its ratings. For the ICC only, pairs with $k{>}5$ are trimmed to five ratings by dropping the rating furthest from the median, and the $30$ pairs with $k{=}4$ are padded with their mode.
No personally identifiable information was collected. The platform's worker identifiers, used only for payment and de-duplication, will be replaced by salted hashes in the release for the held-out wave, and first-wave ratings carry no identifier (\cref{app:provenance}).

\paragraph{The \aifword{} template.}
\aifword{} is our shorthand, not a released variant. Affective Image Filter~\citep{weng2023aif} takes free-text emotional descriptions rather than emotion labels, so we drive it with the template \emph{``a photo that feels [emotion]''} to give it a Mikels target.
In pilot inspection its outputs were often unresponsive to the target, and the $100$ pairs we kept are cases where it produced a discernible edit, chosen by inspection before any metric was computed.
These edits are not visually subtle. Their mean pixel change is above that of \emoeditor{} edits and close to that of \emoeditM{} edits, so edit size does not explain why the judges fail on them.

\paragraph{Editor coverage and sampling rationale.}
Per-editor pair counts in AffectEdit are unbalanced by design, with AIF-Word ($n{=}100$), EmoEditor ($n{=}155$), EmoEdit ($n{=}260$), Qwen-Image-Edit ($n{=}445$), and FLUX.1 Kontext ($n{=}446$).
We gave full coverage to the zero-shot editors (FLUX.1 Kontext, Qwen-Image-Edit), which are not trained with the EmoSet-trained classifiers behind several of the metrics we evaluate (Emo-S, Emo-A, ESMI's emotion term and \paef{}'s ES), so no metric was fitted to their outputs. We reduced coverage of EmoEdit, whose training pairs were selected with the classifier behind Emo-S, Emo-A and ES, and of EmoEditor, whose training pairs are labelled and whose outputs are selected at inference by its own emotion predictor trained on EmoSet, the data behind that classifier; both are close to those classifiers and could inflate every metric built on them. This is the in-distribution effect we report in \cref{tab:editor_ranking}.
We further reduced coverage of \aifword{} for the reason given above.
Per-emotion stratification was preserved within each editor budget.

\paragraph{Uses.}
AffectEdit is intended for evaluating affective image editing metrics.
The source images come from public research datasets, and some show people, including children. Edits toward negative emotions can transform them in unflattering or unsettling ways, so the data must not be used to identify or characterise the people shown; the figures that show such edits (\cref{fig:teaser,fig:bucket_cases}) do so only to illustrate how metrics score them.

\paragraph{Distribution and licensing.}
Our ratings, per-pair scores and annotations will be released under CC BY 4.0 upon acceptance. The images keep the terms of their sources and editors, which differ, so there is no blanket licence.
OASIS images~\citep{kurdi2017oasis} were selected by their authors as free to edit and redistribute.
The EmoEdit-416 originals are Unsplash and Pexels photographs, whose licences permit modification and redistribution.
The EmoPair-504 originals are EmoSet photographs~\citep{yang2023emoset} obtained through EmoPair~\citep{lin2025make}, which declares no licence, so we will not redistribute them and will release a script that restores them from their source by checksum.
Edits keep the terms of the editor that produced them: FLUX.1 Kontext outputs fall under its non-commercial licence, which requires disclosing that they are AI-generated and forbids using them to train a competing model; Qwen-Image-Edit is Apache 2.0; EmoEdit and EmoEditor declare no licence.
Every edited image is AI-generated, and the release will say so.

\paragraph{Maintenance.}
Upon acceptance we will host AffectEdit at a public address and maintain it for at least three years after publication.

%% file: sections_arxiv/appendix_guide.tex
\section{Guide to the appendix}
\label{app:guide}

Each row names a topic that the main text leaves to this appendix and the place that answers it.

\begin{table}[h]
\centering
\caption{\textbf{Where each topic is answered.}}
\label{tab:guide}
\setlength{\tabcolsep}{6pt}
\small
\begin{tabular}{@{}l l@{}}
\toprule
\headrow Pointer & Here \\
\midrule
Rating interface, worker qualification, every $4$ counted as a $3$ & \cref{app:human_study}, \cref{fig:hit_ui,tab:waves_full} \\
All four probes and the pass test & \cref{app:probes}, \cref{tab:probes_all4} \\
A shift, not a distance to the target & \cref{app:displacement} \\
NRC-VAD coordinates of the eight targets & \cref{tab:nrc_vad} \\
Every weight on DA from $0.3$ to $0.9$ & \cref{tab:weight_sweep} \\
Minimum and harmonic mean after rescaling & \cref{tab:operators_app} \\
The $16$ slices and the content categories & \cref{tab:robustness_app,tab:categories_app} \\
Judges that were not timed & \cref{tab:vlm_scale,tab:learned_evals} \\
What the judges see, their rubric, no prompt search & \cref{app:vlm_judge} \\
The judges' content-swap AUC & \cref{tab:probes} \\
Filter-only edits, and agreement inside two editors & \cref{tab:within_editor_all} \\
Largest edits, colour cues and faces & \cref{tab:subsets_app} \\
The fire shortcut, which signal carries it, and how it is reported & \cref{tab:bias_app,tab:bias_components_app}, \cref{app:ethics} \\
Ethics approval, pay and hashed rater identifiers & \cref{app:ethics}, \cref{app:provenance} \\
Edit instructions written by InternVL3.5-14B & \cref{app:instruction_gen} \\
Release of the benchmark, ratings and code & \cref{app:reproducibility} \\
\bottomrule
\end{tabular}
\end{table}

\textbf{Conventions.}
\label{app:bootstrap}
Agreement is Kendall's $\tau_b$ with the mean human rating of each pair.
Because one source image appears in several pairs, intervals come from a cluster bootstrap that resamples the $731$ source images with all their pairs, and they span the $2.5$th to $97.5$th percentiles.
Two methods are compared on the same resamples, and $P$ is the share of resamples in which the first scores higher. As in the main text, a difference is significant when one method scores higher in at least $95\%$ of the resamples.
Unless a table says otherwise, intervals and $P$ come from one draw ($B{=}2{,}000$, seed $20260725$), so they are paired across tables. The operator sweep, the probes, the cue audit and the subsets use draws of their own, and the fine-tuned judges are compared with \paef{} fold by fold.
Within a family of tests we correct for multiplicity, with Holm's procedure~\citep{holm1979simple} for the operator sweep and Bonferroni for the cue audit and the subset contrasts.
An analysis \emph{fixed in advance} had its data, measure, test and decision rule written down before its first number was computed. Analyses chosen afterwards are marked post hoc or exploratory where they appear.

%% file: tables_arxiv/probes_all4.tex
\ours \paef{} & 0 \cmark & 0 \cmark & 0 \cmark & 0 \cmark \\
$\tfrac12(E{+}C)$, additive & 0 \cmark & 0 \cmark & 0 \cmark & 0 \xmark \\
\midrule
$E{=}\tfrac12(\mathrm{DA}{+}\mathrm{ES})$ & 4 \cmark & 34 \xmark & 0 \cmark & 0 \cmark \\
ES ($=$ Emo-S) & 2 \cmark & 32 \xmark & 0 \cmark & 0 \cmark \\
DA ($=$ FindingEmo-DA) & 12 \cmark & 26 \xmark & 0 \cmark & 0 \cmark \\
\midrule
$C$ ($=$ DINOv2 cosine) & 0 \cmark & 0 \cmark & 21 \xmark & 100 \xmark \\
CLIP-I & 0 \cmark & 0 \cmark & 18 \xmark & 100 \xmark \\

%% file: tables_arxiv/probes.tex
\ours \paef{} & 20 & 0 \cmark & 0.84 & 0 \cmark & 0.92 \\
\midrule
\tabgroup{6}{Emotion only} \\
\quad Emo-S ($=$ ES) & 20 & 32 \xmark & 0.46 & 0 \cmark & 0.87 \\
\quad Emo-A & 32 & 39 \xmark & 0.47 & 8 \cmark & 0.62 \\
\quad CLIPScore & 20 & 29 \xmark & 0.45 & 4 \cmark & 0.74 \\
\quad FindingEmo-DA ($=$ DA) & 20 & 26 \xmark & 0.47 & 0 \cmark & 0.93 \\
\quad OASIS-DA & 20 & 29 \xmark & 0.53 & 0 \cmark & 0.95 \\
\quad $S_\text{emo}$ (ESMI) & 20 & 34 \xmark & 0.47 & 0 \cmark & 0.90 \\
\tabgroup{6}{ESMI and its structure term} \\
\quad ESMI & 20 & 31 \xmark & 0.48 & 0 \cmark & 1.00 \\
\quad $S_\text{str}$ (ESMI's structure term) & 20 & 16 \xmark & 0.51 & 0 \cmark & 1.00 \\
\tabgroup{6}{Scene only} \\
\quad DINOv2 cosine ($=C$) & 20 & 0 \cmark & 1.00 & 100 \xmark & 0.00 \\
\quad CLIP-I & 20 & 0 \cmark & 0.98 & 100 \xmark & 0.00 \\
\quad SSIM & 20 & 0 \cmark & 0.89 & 100 \xmark & 0.00 \\
\quad PSNR & 20 & 0 \cmark & 0.86 & 100 \xmark & 0.00 \\
\quad $-$LPIPS & 20 & 0 \cmark & 0.97 & 100 \xmark & 0.00 \\
\midrule
\tabgroup{6}{MLLM judges, labelled composites} \\
\quad InternVL3.5-2B & 80 & 69 \xmark & 0.55 & 80 \xmark & 0.51 \\
\quad InternVL3.5-4B & 59 & 21 \xmark & 0.72 & 13 \cmark & 0.84 \\
\quad InternVL3.5-14B & 36 & 21 \xmark & 0.70 & 0 \cmark & 0.94 \\
\quad InternVL3.5-38B & 39 & 24 \xmark & 0.64 & 8 \cmark & 0.90 \\
\quad Qwen2.5-VL-7B & 51 & 29 \xmark & 0.66 & 28 \xmark & 0.64 \\
\quad Qwen2.5-VL-32B & 43 & 34 \xmark & 0.58 & 6 \cmark & 0.84 \\
\quad Qwen3-VL-32B & 58 & 2 \cmark & 0.96 & 6 \cmark & 0.87 \\
\quad EmoVIT-recipe Qwen2.5-VL-7B & 45 & 23 \xmark & 0.66 & 30 \xmark & 0.58 \\
\tabgroup{6}{Learned evaluators} \\
\quad EditReward & 20 & 3 \cmark & 0.74 & 0 \xmark & 0.54 \\
\quad HPSv3 & 20 & 19 \xmark & 0.49 & 14 \cmark & 0.56 \\
\quad EditScore & 21 & 0 \cmark & 0.97 & 0 \cmark & 0.97 \\
\quad VIEScore$^{a}$ & 21 & 6 \cmark & 0.64 & 0 \cmark & 0.87 \\

%% file: tables_arxiv/factorial.tex
\tabgroup{8}{Emotion term $S_\text{emo}$ (ESMI's)} \\
\quad $+\,S_\text{str}$ (ESMI) & +0.092 & +0.083 & +0.086 & ${>}0.99$ & 12.1 & 31\,\xmark & 0\,\cmark \\
\quad $\times\,S_\text{str}$ & +0.073 & +0.085 & +0.080 & ${>}0.99$ & 12.4 & 29\,\xmark & 0\,\cmark \\
\quad $+\,C$ & +0.154 & +0.112 & +0.124 & ${>}0.99$ & 7.4 & 0\,\cmark & 0\,\cmark \\
\quad $\times\,C$ & +0.167 & +0.111 & +0.129 & ${>}0.99$ & 7.1 & 0\,\cmark & 0\,\cmark \\
\tabgroup{8}{Emotion term ES (classifier shift)} \\
\quad $+\,S_\text{str}$ & +0.109 & +0.125 & +0.118 & ${>}0.99$ & 5.3 & 31\,\xmark & 0\,\cmark \\
\quad $\times\,S_\text{str}$ & +0.162 & +0.172 & +0.164 & ${>}0.99$ & 6.0 & 32\,\xmark & 0\,\cmark \\
\quad $+\,C$ & +0.142 & +0.164 & +0.154 & ${>}0.99$ & 3.2 & 0\,\cmark & 0$^a$\,\xmark \\
\quad $\times\,C$ (\paef{} without DA) & +0.198 & +0.185 & +0.184 & ${>}0.99$ & 2.1 & 0\,\cmark & 0\,\cmark \\
\midrule
\ours \paef{}, $\tfrac12(\mathrm{DA}{+}\mathrm{ES}){\cdot}C$ & +0.213 & +0.229 & +0.219 & --- & 2.1 & 0\,\cmark & 0\,\cmark \\
\midrule
\tabgroup{8}{\textup{\paef{}} with one part changed} \\
\quad no gate: $E$ & +0.194 & +0.215 & +0.203 & ${>}0.99$ & 4.3 & 34\,\xmark & 0\,\cmark \\
\quad no ES: $\mathrm{DA}{\cdot}C$ & +0.193 & +0.213 & +0.204 & 0.82 & 5.3 & 0\,\cmark & 0\,\cmark \\
\quad $+$ for $\times$: $\tfrac12(E{+}C)$ & +0.140 & +0.156 & +0.148 & ${>}0.99$ & 3.5 & 0\,\cmark & 0$^a$\,\xmark \\
\quad ES from zero-shot CLIP$^\dagger$ & +0.237 & +0.267 & +0.253 & 0.01 & 5.0 & 0\,\cmark & 0\,\cmark \\

%% file: tables_arxiv/contrasts.tex
$\times$ vs.\ $+$, with $S_\text{emo}$, $S_\text{str}$ & $-$0.019 [$-$0.038, $-$0.000] & \ns{+0.002 [$-$0.012, +0.016]} & \ns{$-$0.006 [$-$0.017, +0.005]} \\
$\times$ vs.\ $+$, with $S_\text{emo}$, $C$ & \ns{+0.013 [$-$0.005, +0.031]} & \ns{$-$0.000 [$-$0.013, +0.013]} & \ns{+0.005 [$-$0.006, +0.016]} \\
$\times$ vs.\ $+$, with ES, $S_\text{str}$ & +0.053 [+0.017, +0.092] & +0.047 [+0.019, +0.073] & +0.047 [+0.025, +0.068] \\
$\times$ vs.\ $+$, with ES, $C$ & +0.057 [+0.010, +0.107] & \ns{+0.021 [$-$0.010, +0.054]} & +0.031 [+0.004, +0.057] \\
\midrule
$C$ vs.\ $S_\text{str}$, with $S_\text{emo}$, $\times$ & +0.094 [+0.048, +0.145] & +0.027 [+0.000, +0.053] & +0.050 [+0.027, +0.074] \\
$C$ vs.\ $S_\text{str}$, with ES, $\times$ & +0.036 [+0.016, +0.059] & +0.013 [+0.000, +0.026] & +0.020 [+0.010, +0.031] \\
ES vs.\ $S_\text{emo}$, with $S_\text{str}$, $\times$ & +0.089 [+0.026, +0.153] & +0.087 [+0.041, +0.133] & +0.085 [+0.046, +0.124] \\
ES vs.\ $S_\text{emo}$, with $C$, $\times$ & \ns{+0.031 [$-$0.033, +0.098]} & +0.074 [+0.026, +0.120] & +0.055 [+0.016, +0.093] \\
\midrule
projection vs.\ magnitude ($\mathrm{DA}{\cdot}C$ vs.\ $\|\cdot\|{\cdot}C$) & +0.042 [+0.012, +0.074] & \ns{+0.020 [$-$0.001, +0.042]} & +0.030 [+0.012, +0.048] \\
clip at zero ($\mathrm{DA}{\cdot}C$ vs.\ unclipped) & \ns{+0.000 [$-$0.004, +0.005]} & \ns{+0.000 [$-$0.002, +0.002]} & \ns{+0.000 [$-$0.002, +0.002]} \\
DA vs.\ magnitude inside \paef{} & +0.012 [+0.001, +0.025] & \ns{+0.001 [$-$0.006, +0.009]} & \ns{+0.006 [$-$0.000, +0.013]} \\
$\max(E,0){\cdot}C$ vs.\ \paef{} & \ns{+0.001 [$-$0.000, +0.002]} & \ns{+0.000 [$-$0.001, +0.002]} & \ns{+0.001 [$-$0.000, +0.002]} \\
ES$'$ vs.\ ES inside \paef{} & \ns{$-$0.052 [$-$0.108, +0.004]} & $-$0.059 [$-$0.099, $-$0.021] & $-$0.054 [$-$0.087, $-$0.024] \\
$\mathrm{ES}'{\cdot}C$ vs.\ $\mathrm{ES}{\cdot}C$ & $-$0.064 [$-$0.130, $-$0.002] & $-$0.072 [$-$0.116, $-$0.027] & $-$0.065 [$-$0.101, $-$0.030] \\

%% file: tables_arxiv/operators.tex
product $E\cdot C$ (\paef{}) & +0.219 & +0.166 & +0.175 & +0.197 & +0.219 \\
\midrule
geometric mean & +0.219 & +0.166 & +0.175 & +0.197 & +0.219 \\
minimum & +0.211 & \textbf{+0.210} & +0.175 & \textbf{+0.220} & +0.212 \\
harmonic mean & \textbf{+0.207} & \textbf{+0.184} & +0.174 & \textbf{+0.216} & +0.214 \\
Hamacher product & --- & \textbf{+0.184} & +0.174 & \textbf{+0.216} & +0.214 \\
Einstein product & --- & \textbf{+0.155} & +0.173 & \textbf{+0.185} & +0.220 \\
\L{}ukasiewicz t-norm & --- & \textbf{+0.142} & \textbf{+0.145} & \textbf{+0.155} & \textbf{+0.163} \\
additive $\tfrac12(E{+}C)$ & \textbf{+0.148} & \textbf{+0.142} & +0.161 & \textbf{+0.157} & \textbf{+0.144} \\
$E$ alone (no gate) & \textbf{+0.203} & +0.203 & +0.203 & +0.203 & +0.204 \\
$C$ alone & \textbf{+0.017} & \textbf{+0.017} & \textbf{+0.017} & \textbf{+0.017} & \textbf{+0.017} \\

%% file: tables_arxiv/weight_sweep.tex
$0.00$ (ES$\cdot C$) & +0.198 & +0.185 & +0.184 & 2.1 & 88 \\
$0.10$ & +0.201 & +0.203 & +0.197 & 2.1 & 87 \\
$0.20$ & +0.204 & +0.211 & +0.204 & 2.1 & 86 \\
$0.30$ & +0.205 & +0.217 & +0.208 & 2.1 & 84 \\
$0.40$ & +0.210 & +0.223 & +0.213 & 2.1 & 83 \\
$0.50$ (\paef{}) & +0.213 & +0.229 & +0.219 & 2.1 & 80 \\
$0.60$ & +0.216 & +0.235 & +0.224 & 1.8 & 76 \\
$0.70$ & +0.219 & +0.241 & +0.229 & 2.1 & 69 \\
$0.80$ & +0.221 & +0.247 & +0.234 & 3.2 & 56 \\
$0.90$ & +0.220 & +0.245 & +0.232 & 4.3 & 32 \\
$0.95$ & +0.216 & +0.237 & +0.226 & 3.9 & 19 \\
$1.00$ (DA$\cdot C$) & +0.193 & +0.213 & +0.204 & 5.3 & 7 \\
$0.854$ (unit-s.d. scaling) & +0.221 & +0.247 & +0.234 & 3.5 & 44 \\

%% file: tables_arxiv/zeroshot_es.tex
$\mathrm{ES}_\text{zs}{\cdot}C$ & +0.242 & +0.229 & +0.248 & +0.151 & 4.6 & 0.9 [0.8, 1.0] & 0 & 0\,\cmark & 0\,\cmark \\
$\tfrac12(\mathrm{DA}{+}\mathrm{ES}_\text{zs}){\cdot}C$ & +0.267 & +0.253 & +0.270 & +0.166 & 5.0 & 0.9 [0.8, 1.0] & 0 & 0\,\cmark & 0\,\cmark \\
\midrule
\ours \paef{}, $\tfrac12(\mathrm{DA}{+}\mathrm{ES}){\cdot}C$ & +0.229 & +0.219 & +0.212 & +0.138 & 2.1 & 0.6 [0.5, 0.9] & 80 & 0\,\cmark & 0\,\cmark \\
$\mathrm{DA}{\cdot}C$ & +0.213 & +0.204 & +0.220 & +0.129 & 5.3 & 0.9 [0.6, 1.0] & 7 & 0\,\cmark & 0\,\cmark \\
$\mathrm{ES}{\cdot}C$ & +0.185 & +0.184 & +0.166 & +0.121 & 2.1 & 0.6 [0.5, 0.9] & 88 & 0\,\cmark & 0\,\cmark \\
$\mathrm{ES}'{\cdot}C$ & +0.113 & +0.120 & +0.131 & +0.109 & 9.6 & 0.5 [0.1, 0.7] & 100 & 0\,\cmark & 0\,\cmark \\
$\tfrac12(\mathrm{DA}{+}\mathrm{ES}'){\cdot}C$ & +0.170 & +0.164 & +0.167 & +0.124 & 8.2 & 0.6 [0.3, 0.7] & 100 & 0\,\cmark & 0\,\cmark \\

%% file: tables_arxiv/waves_capped.tex
\ours \paef{} & +0.213 & +0.229 & +0.219 & --- & +0.224 & +0.218 & --- \\
$\mathrm{DA}{\cdot}C$ & +0.193 & +0.213 & +0.204 & 0.82 & +0.204 & +0.199 & 0.88 \\
$\mathrm{ES}{\cdot}C$ & +0.198 & +0.185 & +0.184 & ${>}0.99$ & +0.180 & +0.184 & ${>}0.99$ \\
$S_\text{emo}{\cdot}S_\text{str}$ & +0.073 & +0.085 & +0.080 & ${>}0.99$ & +0.075 & +0.072 & ${>}0.99$ \\
$\tfrac12(\mathrm{ES}{+}C)$ & +0.142 & +0.164 & +0.154 & ${>}0.99$ & +0.162 & +0.155 & ${>}0.99$ \\
\midrule
FindingEmo-DA & +0.166 & +0.194 & +0.183 & 0.99 & +0.184 & +0.176 & ${>}0.99$ \\
Emo-S & +0.179 & +0.175 & +0.172 & ${>}0.99$ & +0.171 & +0.172 & ${>}0.99$ \\
Emo-A & +0.177 & +0.163 & +0.167 & 0.99 & +0.164 & +0.168 & 0.99 \\
OASIS-DA & +0.115 & +0.172 & +0.150 & ${>}0.99$ & +0.165 & +0.143 & ${>}0.99$ \\
CLIPScore & +0.114 & +0.097 & +0.101 & ${>}0.99$ & +0.099 & +0.100 & ${>}0.99$ \\
$S_\text{emo}$ & +0.123 & +0.100 & +0.108 & ${>}0.99$ & +0.091 & +0.101 & ${>}0.99$ \\
ESMI & +0.092 & +0.083 & +0.086 & ${>}0.99$ & +0.073 & +0.079 & ${>}0.99$ \\
DINOv2 cosine & \ns{+0.008} & \ns{+0.020} & \ns{+0.017} & ${>}0.99$ & +0.019 & +0.016 & ${>}0.99$ \\
$S_\text{str}$ & $-$0.072 & \ns{$-$0.030} & $-$0.045 & ${>}0.99$ & $-$0.035 & $-$0.047 & ${>}0.99$ \\
CLIP-I & \ns{$-$0.061} & $-$0.063 & $-$0.063 & ${>}0.99$ & $-$0.059 & $-$0.060 & ${>}0.99$ \\
SSIM & $-$0.104 & \ns{$-$0.040} & $-$0.064 & ${>}0.99$ & $-$0.033 & $-$0.059 & ${>}0.99$ \\
PSNR & $-$0.161 & $-$0.182 & $-$0.173 & ${>}0.99$ & $-$0.172 & $-$0.165 & ${>}0.99$ \\
$-$LPIPS & \ns{$-$0.053} & \ns{+0.012} & \ns{$-$0.015} & ${>}0.99$ & +0.016 & $-$0.010 & ${>}0.99$ \\
\midrule
InternVL3.5-1B & +0.141 & +0.064 & +0.089 & ${>}0.99$ & +0.067 & +0.092 & ${>}0.99$ \\
InternVL3.5-2B & +0.090 & +0.049 & +0.058 & ${>}0.99$ & +0.044 & +0.056 & ${>}0.99$ \\
InternVL3.5-4B & +0.319 & +0.299 & +0.297 & ${<}0.01$ & +0.295 & +0.295 & ${<}0.01$ \\
InternVL3.5-8B & +0.290 & +0.253 & +0.259 & 0.03 & +0.250 & +0.256 & 0.04 \\
InternVL3.5-14B & +0.364 & +0.325 & +0.329 & ${<}0.01$ & +0.319 & +0.327 & ${<}0.01$ \\
InternVL3.5-38B & +0.344 & +0.317 & +0.318 & ${<}0.01$ & +0.305 & +0.310 & ${<}0.01$ \\
Qwen2.5-VL-7B & +0.227 & +0.195 & +0.200 & 0.76 & +0.193 & +0.201 & 0.74 \\
Qwen2.5-VL-32B & +0.333 & +0.295 & +0.299 & ${<}0.01$ & +0.289 & +0.294 & ${<}0.01$ \\
Qwen3-VL-32B & +0.371 & +0.338 & +0.339 & ${<}0.01$ & +0.332 & +0.335 & ${<}0.01$ \\
EmoVIT & +0.097 & +0.081 & +0.091 & ${>}0.99$ & +0.083 & +0.093 & ${>}0.99$ \\
EmoVIT-recipe Qwen2.5-VL-7B & +0.321 & +0.210 & +0.241 & 0.17 & +0.208 & +0.243 & 0.16 \\
Qwen2.5-VL-7B (matched runner) & +0.246 & +0.205 & +0.214 & 0.57 & +0.209 & +0.219 & 0.49 \\
\midrule
EditReward & +0.301 & +0.285 & +0.283 & ${<}0.01$ & +0.273 & +0.277 & ${<}0.01$ \\
HPSv3 & +0.275 & +0.255 & +0.253 & 0.05 & +0.261 & +0.260 & 0.03 \\
EditScore & +0.231 & +0.234 & +0.227 & 0.35 & +0.234 & +0.229 & 0.30 \\
VIEScore & +0.172 & +0.162 & +0.163 & 0.99 & +0.156 & +0.162 & 0.99 \\

%% file: tables_arxiv/slices_summary.tex
\ours \paef{} & 0 & 15 & +0.08 [$-$0.02, +0.10] & +0.30 & --- \\
$\mathrm{DA}{\cdot}C$ & 0 & 15 & +0.06 [$-$0.01, +0.10] & +0.31 & 0.52 \\
$\mathrm{ES}{\cdot}C$ & 0 & 14 & +0.05 [$-$0.06, +0.08] & +0.28 & 0.91 \\
\midrule
FindingEmo-DA & 0 & 14 & +0.06 [$-$0.06, +0.08] & +0.30 & 0.74 \\
Emo-S & 0 & 12 & +0.04 [$-$0.08, +0.07] & +0.27 & 0.94 \\
Emo-A & 0 & 8 & +0.03 [$-$0.13, +0.07] & +0.29 & 0.90 \\
OASIS-DA & 1 & 9 & $-$0.01 [$-$0.15, +0.03] & +0.31 & 0.98 \\
CLIPScore & 2 & 7 & $-$0.03 [$-$0.17, +0.01] & +0.24 & 0.99 \\
$S_\text{emo}$ & 0 & 8 & +0.02 [$-$0.09, +0.05] & +0.22 & 0.92 \\
ESMI & 0 & 5 & +0.02 [$-$0.12, +0.03] & +0.22 & 0.97 \\
DINOv2 cosine & 5 & 0 & $-$0.15 [$-$0.25, $-$0.09] & +0.09 & ${>}0.99$ \\
$S_\text{str}$ & 14 & 0 & $-$0.19 [$-$0.33, $-$0.13] & +0.03 & ${>}0.99$ \\
CLIP-I & 14 & 0 & $-$0.22 [$-$0.31, $-$0.15] & +0.04 & ${>}0.99$ \\
\midrule
InternVL3.5-1B & 3 & 5 & $-$0.21 [$-$0.35, $-$0.08] & +0.18 & ${>}0.99$ \\
InternVL3.5-2B & 3 & 1 & $-$0.06 [$-$0.21, $-$0.03] & +0.13 & ${>}0.99$ \\
InternVL3.5-4B & 1 & 14 & $-$0.01 [$-$0.18, +0.08] & +0.42 & 0.90 \\
InternVL3.5-8B & 1 & 14 & $-$0.10 [$-$0.25, +0.03] & +0.37 & 0.97 \\
InternVL3.5-14B & 1 & 14 & $-$0.09 [$-$0.24, +0.06] & +0.50 & 0.95 \\
InternVL3.5-38B & 1 & 14 & $-$0.15 [$-$0.30, $-$0.00] & +0.42 & 0.99 \\
Qwen2.5-VL-7B & 1 & 10 & $-$0.06 [$-$0.23, +0.05] & +0.32 & 0.95 \\
Qwen2.5-VL-32B & 1 & 15 & $-$0.08 [$-$0.23, +0.07] & +0.45 & 0.94 \\
Qwen3-VL-32B & 0 & 15 & +0.05 [$-$0.09, +0.14] & +0.44 & 0.53 \\
EmoVIT & 3 & 6 & $-$0.10 [$-$0.28, $-$0.03] & +0.18 & ${>}0.99$ \\
EmoVIT-recipe Qwen2.5-VL-7B & 1 & 11 & $-$0.07 [$-$0.23, +0.05] & +0.35 & 0.95 \\
Qwen2.5-VL-7B (matched runner) & 0 & 12 & +0.01 [$-$0.16, +0.05] & +0.40 & 0.94 \\

%% file: tables_arxiv/learned_evals.tex
\ours \paef{} & CLIP, DINOv2 & 0.059 & 1406 & 1406 & +0.213 & +0.229 & +0.219 & --- & 2.1 \\
\midrule
EditReward & MiMo-VL-7B & 0.37 & 1406 & 1406 & +0.301 & +0.285 & +0.283 & ${<}0.01$ & 4.3 \\
HPSv3 & Qwen2-VL-7B & 0.31 & 1406 & 1406 & +0.275 & +0.255 & +0.253 & 0.05 & 7.1 \\
HPSv3, edit $-$ original & Qwen2-VL-7B & 0.31 & 1406 & 1406 & +0.156 & +0.189 & +0.171 & 0.99 & 7.4 \\
EditScore & Qwen2.5-VL-7B & 4.7 & 1406 & 165 & +0.231 & +0.234 & +0.227 & 0.35 & 8.4 \\
VIEScore & Qwen2.5-VL-7B & 5.8 & 1209 & 23 & +0.172 & +0.162 & +0.163 & 0.99 & 3.8 \\
VIEScore (pen.\ $1.05$) & Qwen2.5-VL-7B & --- & 550 & 20 & +0.044 & +0.197 & +0.139 & 0.99 & 6.9 \\

%% file: tables_arxiv/within_editor_trim.tex
\tabgroup{9}{Training-free} \\
\ours \quad \paef{} & +0.219 & +0.138 [+0.099, +0.174] & --- & +0.248 & +0.300 & \ns{+0.100} & +0.082 & +0.090 \\
\quad $\mathrm{DA}{\cdot}C$ & +0.204 & +0.129 [+0.091, +0.164] & 0.72 & +0.214 & +0.267 & +0.145 & \ns{+0.061} & +0.091 \\
\quad $\mathrm{ES}{\cdot}C$ & +0.184 & +0.121 [+0.083, +0.157] & 0.99 & +0.214 & +0.281 & \ns{+0.059} & +0.076 & +0.074 \\
\quad FindingEmo-DA & +0.183 & +0.121 [+0.085, +0.157] & 0.85 & +0.223 & +0.254 & \ns{+0.081} & +0.074 & +0.082 \\
\quad Emo-S & +0.172 & +0.116 [+0.075, +0.153] & 0.99 & +0.216 & +0.268 & \ns{+0.042} & +0.078 & \ns{+0.070} \\
\quad Emo-A & +0.167 & +0.136 [+0.092, +0.179] & 0.56 & \ns{+0.028} & +0.285 & \ns{+0.101} & +0.118 & +0.103 \\
\quad OASIS-DA & +0.150 & +0.096 [+0.059, +0.130] & 0.99 & +0.225 & +0.258 & \ns{+0.000} & \ns{+0.057} & \ns{+0.044} \\
\quad CLIPScore & +0.101 & +0.075 [+0.038, +0.112] & ${>}0.99$ & \ns{$-$0.025} & +0.166 & \ns{+0.074} & \ns{+0.053} & \ns{+0.066} \\
\quad $S_\text{emo}$ & +0.108 & +0.109 [+0.073, +0.145] & 0.93 & \ns{+0.126} & +0.223 & \ns{+0.083} & +0.082 & +0.075 \\
\quad ESMI & +0.086 & +0.088 [+0.051, +0.125] & 0.99 & \ns{+0.081} & +0.217 & \ns{+0.070} & \ns{+0.056} & \ns{+0.052} \\
\tabgroup{9}{MLLM judges} \\
\quad InternVL3.5-1B & +0.089 & +0.048 [+0.007, +0.086] & ${>}0.99$ & $-$0.211 & \ns{+0.077} & \ns{$-$0.054} & \ns{+0.067} & +0.107 \\
\quad InternVL3.5-2B & +0.058 & \ns{+0.023 [$-$0.021, +0.064]} & ${>}0.99$ & \ns{$-$0.055} & \ns{$-$0.031} & \ns{$-$0.054} & \ns{+0.057} & \ns{+0.063} \\
\quad InternVL3.5-4B & +0.297 & +0.163 [+0.119, +0.205] & 0.19 & \ns{$-$0.008} & +0.214 & \ns{+0.019} & +0.244 & +0.140 \\
\quad InternVL3.5-8B & +0.259 & +0.154 [+0.117, +0.192] & 0.26 & \ns{$-$0.101} & +0.194 & +0.135 & +0.222 & +0.128 \\
\quad InternVL3.5-14B & +0.329 & +0.207 [+0.168, +0.244] & ${<}0.01$ & \ns{$-$0.090} & +0.323 & \ns{+0.116} & +0.257 & +0.188 \\
\quad InternVL3.5-38B & +0.318 & +0.177 [+0.138, +0.215] & 0.06 & \ns{$-$0.147} & +0.280 & \ns{+0.093} & +0.178 & +0.219 \\
\quad Qwen2.5-VL-7B & +0.200 & +0.096 [+0.054, +0.137] & 0.93 & \ns{$-$0.060} & \ns{+0.062} & \ns{+0.096} & +0.129 & +0.117 \\
\quad Qwen2.5-VL-32B & +0.299 & +0.184 [+0.145, +0.222] & 0.03 & \ns{$-$0.085} & +0.279 & +0.176 & +0.202 & +0.173 \\
\quad Qwen3-VL-32B & +0.339 & +0.191 [+0.153, +0.229] & 0.01 & \ns{+0.050} & +0.278 & +0.183 & +0.234 & +0.133 \\
\quad EmoVIT recipe, Qwen2.5-VL-7B & +0.241 & +0.129 [+0.087, +0.172] & 0.63 & \ns{$-$0.071} & +0.189 & \ns{+0.078} & +0.114 & +0.173 \\
\quad Qwen2.5-VL-7B, LoRA-tuned & +0.313 & +0.203 [+0.169, +0.237] & ${<}0.01$ & +0.197 & +0.320 & +0.216 & +0.154 & +0.182 \\
\quad Qwen2.5-VL-7B, LoRA, grouped folds & +0.302 & +0.197 [+0.162, +0.232] & ${<}0.01$ & +0.145 & +0.321 & +0.254 & +0.172 & +0.141 \\
\tabgroup{9}{Learned evaluators} \\
\quad EditReward & +0.283 & +0.159 [+0.124, +0.192] & 0.16 & \ns{$-$0.034} & +0.143 & +0.196 & +0.172 & +0.185 \\
\quad HPSv3 & +0.253 & +0.124 [+0.086, +0.161] & 0.72 & \ns{$-$0.064} & \ns{+0.045} & +0.228 & +0.141 & +0.159 \\
\quad EditScore & +0.227 & +0.098 [+0.060, +0.136] & 0.93 & \ns{$-$0.101} & \ns{+0.060} & +0.182 & +0.095 & +0.139 \\

%% file: tables_arxiv/editor_ranking_metrics.tex
Humans & --- & \qwenedit{} \\
\midrule
\ours \paef{} & +0.60 & \emoeditM{} \\
$\mathrm{ES}{\cdot}C$ & +0.60 & \emoeditM{} \\
$\mathrm{DA}{\cdot}C$ & +1.00 & \qwenedit{} \\
Emo-S & +0.60 & \emoeditM{} \\
Emo-A & +0.60 & \emoeditM{} \\
FindingEmo-DA & +0.60 & \emoeditM{} \\
ESMI & +0.10 & \emoeditM{} \\
CLIP-I & $-$0.10 & \emoeditM{} \\

%% file: tables_arxiv/topband.tex
\ours \paef{} & 31.6 [26.4, 37.4] & 2.1 [0.4, 3.9] & --- \\
$\mathrm{DA}{\cdot}C$ & 29.4 [23.9, 35.0] & 5.3 [2.8, 8.1] & ${>}0.99$ \\
$\mathrm{ES}{\cdot}C$ & 31.9 [26.3, 37.1] & 2.1 [0.4, 4.0] & 0.14 \\
\midrule
Emo-S & 29.8 [24.5, 35.5] & 5.0 [2.5, 7.7] & ${>}0.99$ \\
Emo-A & 29.6 [25.4, 33.8] & 8.5 [6.0, 11.0] & ${>}0.99$ \\
FindingEmo-DA & 29.4 [23.7, 34.5] & 7.4 [4.9, 11.2] & ${>}0.99$ \\
OASIS-DA & 28.0 [22.6, 33.0] & 8.9 [5.9, 12.6] & ${>}0.99$ \\
CLIPScore & 27.7 [22.5, 33.9] & 8.2 [4.9, 11.3] & ${>}0.99$ \\
$S_\text{emo}$ & 27.3 [22.6, 32.4] & 12.8 [9.1, 16.9] & ${>}0.99$ \\
ESMI & 24.5 [19.5, 29.4] & 12.1 [8.6, 16.4] & ${>}0.99$ \\
$S_\text{str}$ & 17.4 [13.2, 22.3] & 18.4 [13.8, 23.2] & ${>}0.99$ \\
DINOv2 cosine & 16.7 [12.1, 21.3] & 21.6 [17.1, 26.2] & ${>}0.99$ \\
CLIP-I & 16.0 [12.2, 20.4] & 25.5 [20.4, 30.2] & ${>}0.99$ \\
SSIM & 19.5 [15.0, 24.3] & 16.3 [12.4, 20.6] & ${>}0.99$ \\
PSNR & 13.8 [9.8, 18.1] & 26.2 [20.9, 30.5] & ${>}0.99$ \\
$-$LPIPS & 15.6 [11.6, 20.6] & 18.8 [14.5, 23.4] & ${>}0.99$ \\
\midrule
InternVL3.5-1B & 23.5 [19.9, 27.1] & 14.7 [11.7, 17.7] & ${>}0.99$ \\
InternVL3.5-2B & 21.4 [18.7, 24.3] & 15.4 [13.4, 17.4] & ${>}0.99$ \\
InternVL3.5-4B & 28.9 [25.4, 32.5] & 8.1 [6.2, 10.1] & ${>}0.99$ \\
InternVL3.5-8B & 29.0 [25.5, 32.6] & 8.0 [6.0, 10.2] & ${>}0.99$ \\
InternVL3.5-14B & 35.9 [31.6, 40.3] & 5.2 [3.1, 7.3] & ${>}0.99$ \\
InternVL3.5-38B & 32.2 [28.4, 36.2] & 6.5 [4.5, 8.5] & ${>}0.99$ \\
Qwen2.5-VL-7B & 26.8 [23.6, 30.2] & 10.4 [8.4, 12.5] & ${>}0.99$ \\
Qwen2.5-VL-32B & 38.7 [33.2, 44.3] & 3.8 [1.9, 6.3] & 0.95 \\
Qwen3-VL-32B & 30.0 [26.7, 33.3] & 5.2 [3.6, 6.7] & ${>}0.99$ \\
EmoVIT & 25.1 [20.9, 29.6] & 12.2 [9.1, 15.4] & ${>}0.99$ \\
EmoVIT-recipe Qwen2.5-VL-7B & 28.6 [25.0, 32.2] & 8.8 [6.7, 11.1] & ${>}0.99$ \\
\midrule
EditReward & 36.2 [31.0, 42.6] & 4.3 [2.1, 6.8] & 0.96 \\
HPSv3 & 33.3 [28.2, 39.4] & 7.1 [4.0, 9.9] & ${>}0.99$ \\
HPSv3 (edit minus original) & 23.0 [18.2, 28.6] & 7.4 [4.7, 11.0] & ${>}0.99$ \\
EditScore & 30.1 [24.9, 35.9] & 8.4 [5.2, 11.7] & ${>}0.99$ \\
VIEScore (Qwen2.5-VL-7B) & 25.5 [20.4, 30.8] & 3.8 [1.7, 6.4] & 0.92 \\

%% file: tables_arxiv/bias_residuals_cells.tex
warm $\to$ positive & 561 & $-$0.74 & [$-$3.78, +2.26] & 0.6260 \\
warm $\to$ amusement & 173 & +3.67 & [$-$2.10, +9.22] & 0.2213 \\
fire $\to$ anger & 244 & +5.04 & [+1.27, +8.83] & 0.0100 \\
fire $\to$ anger+fear & 454 & +4.22 & [+1.46, +7.05] & 0.0013 \\
dark $\to$ sadness & 155 & +0.61 & [$-$5.57, +6.61] & 0.8367 \\
dark $\to$ fear & 210 & $-$1.90 & [$-$5.80, +2.04] & 0.3460 \\
dark $\to$ sad+fear & 365 & $-$1.08 & [$-$4.33, +2.27] & 0.5440 \\
balloon $\to$ amusement & 173 & +5.76 & [+0.23, +10.88] & 0.0367 \\
balloon $\to$ excitement & 140 & $-$5.64 & [$-$12.16, +1.04] & 0.1007 \\
balloon $\to$ amus+exc & 313 & +1.61 & [$-$2.59, +5.95] & 0.4600 \\
celebr $\to$ amus+exc & 313 & +0.63 & [$-$3.28, +4.45] & 0.7407 \\

%% file: tables_arxiv/bias_components.tex
warm $\to$ positive & 561 & $-$1.92 [$-$4.88, +1.42] & +0.97 [$-$2.08, +4.15] & $-$0.74 \\
fire $\to$ anger & 244 & +6.37 [+2.49, +10.26] & $-$0.62 [$-$4.05, +2.86] & +5.04 \\
fire $\to$ anger+fear$^\ddagger$ & 454 & +5.23 [+2.38, +8.19] & +0.26 [$-$2.37, +2.95] & +4.22 \\
dark $\to$ sad+fear & 365 & +0.51 [$-$2.84, +3.81] & $-$0.57 [$-$3.81, +2.63] & $-$1.08 \\
balloon $\to$ amus+exc & 313 & +1.10 [$-$3.30, +5.36] & +0.69 [$-$3.38, +5.01] & +1.61 \\

%% file: tables_arxiv/e8_subsets.tex
ALL (full benchmark) & reference & 1406 & +0.219 & [+0.186, +0.253] \\
Person (zero-shot labeller, as registered) & protocol & 350 & +0.188 & [+0.121, +0.258] \\
not Person (zero-shot labeller) & protocol & 1056 & +0.224 & [+0.185, +0.263] \\
Fire added ($>$0.5) & protocol & 67 & +0.281 & [+0.102, +0.442] \\
no fire added & protocol & 1339 & +0.205 & [+0.171, +0.242] \\
Balloon added ($>$0.5) & protocol & 39 & $-$0.003 & [$-$0.249, +0.242] \\
no balloon added & protocol & 1367 & +0.223 & [+0.190, +0.258] \\
Strong colour change (top tercile) & protocol & 469 & +0.219 & [+0.158, +0.278] \\
weak/medium colour change & protocol & 937 & +0.207 & [+0.164, +0.250] \\
Edit size: small tercile & exploratory & 469 & +0.195 & [+0.135, +0.253] \\
Edit size: medium tercile & exploratory & 468 & +0.259 & [+0.200, +0.319] \\
Edit size: large tercile & exploratory & 469 & +0.126 & [+0.062, +0.187] \\
Conflicting cue (cue vs target valence) & exploratory & 428 & +0.286 & [+0.223, +0.345] \\
congruent cue & exploratory & 978 & +0.187 & [+0.145, +0.226] \\
Strong AND conflicting cue & exploratory & 115 & +0.361 & [+0.246, +0.468] \\
Strong AND congruent cue & exploratory & 354 & +0.085 & [+0.014, +0.152] \\
Face (face probe) & exploratory & 330 & +0.203 & [+0.131, +0.279] \\
no face (face probe) & exploratory & 1076 & +0.218 & [+0.178, +0.257] \\
Face (hand label, else probe) & exploratory & 319 & +0.218 & [+0.145, +0.295] \\
no face (hand label, else probe) & exploratory & 1087 & +0.214 & [+0.176, +0.254] \\
Face (zero-shot CLIP) & exploratory & 214 & +0.180 & [+0.101, +0.259] \\
no face (zero-shot CLIP) & exploratory & 1192 & +0.226 & [+0.189, +0.266] \\
Face (OpenCV detector) & exploratory & 374 & +0.233 & [+0.170, +0.302] \\
no face (OpenCV detector) & exploratory & 1032 & +0.211 & [+0.172, +0.251] \\

%% file: sections_arxiv/appendix_statements.tex
\section{Ethics, broader impact and release}
\label{app:ethics}
\label{app:broader_impact}

\textbf{Human subjects.}
The ratings come from crowdworkers on Amazon Mechanical Turk, who judged ordinary photographs and their edits toward eight emotions, four of them negative.
The study ran under a standing approval for crowdsourced responses to visual stimuli from the Institutional Biosafety and Bioethics Committee of King Abdullah University of Science and Technology (protocol 21IBEC046).
\label{app:compensation}Workers received \$$0.65$ per HIT, about \$$13$ per hour at the median completion time of about $3$ minutes per HIT.
No personal information was collected beyond the platform's worker identifiers, which served only for payment and de-duplication. In the release, held-out-wave identifiers will be replaced by salted hashes, and first-wave ratings carry only their position within each pair (\cref{app:provenance}).
Crowd work carries known labour-equity concerns~\citep{hara2018data}, which fair pay in one study does not remove.

\textbf{What \paef{} measures.}
\paef{} estimates the affect that a typical viewer reads from an edited image, as judged by about five raters per pair.
It does not measure what any individual viewer feels or the mental state of anyone depicted, and using it as either is a misuse.
Single raters disagree substantially (ICC$(2,1){=}0.483$), so its scores describe the population mean rather than any one person.

\textbf{Whose emotions.}
The Mikels taxonomy was developed with American undergraduates~\citep{mikels2005emotional}, the NRC-VAD lexicon is English, and CLIP and DINOv2 are trained on web corpora that over-represent Western imagery.
Our raters came from English-speaking countries, and affective responses to the same image differ across languages and cultures~\citep{mohamed2022artelingo,bhatia2024artelingo28}. A categorical taxonomy is itself contested in affective science~\citep{barrett2017emotions}.
\paef{} therefore measures perceived affect as read by this population, and using it for other populations needs new validation.

\textbf{Inherited biases and a known shortcut.}
CLIP's own audit reports disparities across race, gender and age~\citep{radford2021learning}, DINOv2's reports a bias toward Western and higher-income images~\citep{oquab2023dinov2}, and the EmoEdit classifier adds the category boundaries of its training data.
Our audit against the human ratings found one shortcut that survives correction for multiple comparisons. \paef{} over-rewards added fire when the target is anger or fear, and the excess comes from the EmoSet-trained classifier behind ES (\cref{app:robustness}).
The same classifier selected \emoeditM{}'s training pairs, and every metric built on it ranks that editor first (\cref{app:editor_ranking}), so a comparison between an editor trained against one of \paef{}'s components and one that was not should say so.

\textbf{Dual use.}
\paef{} and AffectEdit produce no images, but a cheap and deterministic score of affective edits lowers the cost of optimising generators toward manipulative imagery, such as propaganda or content built to provoke fear or outrage.
We release no generative model. We have not tested \paef{} as a training reward, and an optimiser could exploit the shortcut above, so such a use needs its own validation.

\textbf{Release.}
Upon acceptance we will release the ratings and scores under CC BY 4.0. Images keep their sources' and editors' terms, and originals whose redistribution is unclear will not be redistributed but can be restored from their source (\cref{app:datasheet}).
The release will include the datasheet and name \paef{}'s known failure modes (\cref{app:robustness}).

\section{Reproducibility statement}
\label{app:reproducibility}

\Cref{sec:method} defines \paef{}. \Cref{app:implementation} gives the backbones, checkpoints, preprocessing and NRC-VAD coordinates, and \cref{app:vlm_judge} the judge prompts, decoding settings and fine-tuning protocol.
\paef{} is implemented in PyTorch~$2.5$ with the OpenAI CLIP package and \texttt{torch.hub} for DINOv2, and the statistics use \texttt{scipy.stats}~$1.17$.
\Cref{app:human_study,app:datasheet} document the data, the rating interface, the restored ratings and the reliability computation.

Upon acceptance we will release the \paef{} package with a demo notebook, the per-pair scores of every metric and judge, the individual ratings with pseudonymous rater identifiers for the held-out wave and the restoration flag, the edited images, the source images that may be redistributed and a script that restores the rest (\cref{app:datasheet}), the probe items with their ratings and scores, and the scripts behind every table and figure.
A test script recomputes Kendall's $\tau_b$ of every metric, judge and learned evaluator on each collection wave and on all pairs, the $16$ slices, the success and failure shares of each top fifth, the judges' numbers of distinct scores and the reliability statistics from these files alone, $1{,}499$ values in all, and checks each against the stored value.
Timings, judge inference and fine-tuning need the models themselves and are not rerun by that script.